\documentclass[11pt,a4paper]{article}
\usepackage[T1]{fontenc}
\usepackage[utf8]{inputenc}
\usepackage{newtxtext,newtxmath}
\usepackage[margin=25mm]{geometry}
\usepackage{amsmath}
\usepackage{graphicx}
\usepackage{longtable,booktabs,array,calc}
\usepackage{microtype}
\usepackage{xurl}
\usepackage[hidelinks]{hyperref}
\usepackage[font=small,labelfont=bf]{caption}
\usepackage{placeins}
\hypersetup{pdftitle={Decision Intelligence Framework: High-Stakes Decision-Making through a Layered Architecture for Governing AI},pdfauthor={Ayoub Merimi, Merieme Askour, Fatimzahra Melki, Niama El Moujahid, Souhail Bakkali, Abdeljalil Sakat, Abdessamad Dine}}
\title{\textbf{Decision Intelligence Framework: High-Stakes Decision-Making through a Layered Architecture for Governing AI}}
\author{Ayoub Merimi, Merieme Askour, Fatimzahra Melki,\\ Niama El Moujahid, Souhail Bakkali, Abdeljalil Sakat,\\ Abdessamad Dine}
\date{}
\begin{document}
\maketitle
\begin{abstract}
Generative AI is moving from assisting individuals to exercising delegated decision authority within organizations. This transition creates an opportunity to turn distributed knowledge into coordinated action and pursue organizational outcomes through continuous decision-making. Yet an organization can go wrong while every AI output passes review. Decision reliability emerges from the sociotechnical system through which decisions are constructed, authorized, executed, and evaluated. Drawing on organizational decision-making, data governance, meaningful human control, and system safety, we propose the Decision Intelligence Framework (DIF), a five-layer architecture for governing AI in high-stakes decision-making. Governed decision capability rests on five complementary layers: Truth, Context, People, Tooling, and Decision. Their interdependencies establish the conditions for progressive delegation while addressing strategic drift, false coherence, productivity theater and convergence toward the average, unowned decisions, and decision hacking. We formalize the conditions for action clearance and derive how improvements in complementary capabilities can expand the set of eligible decisions without changing the underlying AI model. A governed delegation frontier connects this expansion to organizational value, risk, and the cost of control. Five testable propositions and associated measures provide a basis for evaluating this relationship across successive decisions. By connecting output-level reliability with system-level decision reliability, the DIF proposes how decision infrastructure can support the transition from individual assistance to governed, outcome-directed decision systems while preserving strategic alignment, epistemic integrity, and accountability.

\end{abstract}


\section{Introduction}\label{introduction}

The next organizational capability enabled by generative artificial intelligence (GenAI) is the capacity to pursue an outcome through a coordinated sequence of decisions. A service organization can use a Large Language Model (LLM) to help an employee respond to a customer. It can also use AI to coordinate the decisions that determine whether the customer receives what was promised. The second capability spans demand, availability, capacity, contractual obligations and the authority to change a commitment. Its value depends on how the organization brings these elements together.

Evidence from knowledge work establishes a foundation for this development. Access to GenAI assistance increases the number of customer support issues resolved per hour by 15\% on average, with substantial variation across workers (Brynjolfsson et al., 2025). Consultants working within the capabilities of an LLM also complete more tasks and work faster (Dell\textquotesingle Acqua et al., 2026). The gains motivate a larger organizational question: how can the knowledge and judgment made available through AI become a repeatable capability for making and executing consequential decisions?

The question changes the unit of analysis from the task performed by an individual to the decision system operated by an organization. A procurement team may receive accurate advice on contracts, demand and suppliers while approving commitments that collectively exceed available capacity. An organization can go wrong while every AI output passes review. The value of AI assistance depends on the organization\textquotesingle s ability to coordinate feasible commitments, execute them at the right time and evaluate their effects on availability, cost and service. That capacity determines what the organization can entrust to AI.

Research on organizational decision structures distinguishes full delegation, sequential human--AI decisions and aggregated human--AI decisions (Shrestha et al., 2019). Automation and augmentation are interdependent: the organizational consequences of either depend on how the two evolve together (Raisch and Krakowski, 2021). These contributions establish the importance of allocating decision authority. We extend that perspective by examining the capabilities that make a chosen allocation of authority operational and revisable. An organization may authorize a model to recommend a price, authorize a service to publish it within specified limits, or retain approval with a person. Each arrangement requires evidence, contextual constraints, ownership and execution mechanisms appropriate to its scope.

We call this organizational capacity governed decision capability: the ability to formulate, authorize, execute and evaluate decisions in pursuit of an explicit objective, within a defined authority boundary. Its defining feature is the capacity to revise delegation as evidence and circumstances change. Model capability determines which alternatives a system can recognize and evaluate; decision infrastructure determines which alternatives it can justifiably put into effect. Organizations using the same AI model can therefore face different boundaries of legitimate action. The relationship between these two capabilities is the central theoretical question of the DIF.

Existing research supplies the theoretical foundations for this question: data governance (Janssen et al., 2020), organizational learning (Balasubramanian et al., 2022), meaningful human control (Santoni de Sio and van den Hoven, 2018), system safety (Dobbe, 2022) and governance of GenAI (Janssen, 2025; Taeihagh, 2025). Their integration raises an architectural question: what capabilities must an organization establish before a decision system can exercise a particular level of authority, and how can that authority generate sustained organizational value?

We propose the Decision Intelligence Framework (DIF) to establish the conditions under which organizations can exercise delegated AI decision authority. The decision class is the unit of design, the decision instance is the unit of authorization, and the outcome trajectory is the unit of evaluation. The architecture consists of five layers: Truth, Context, People, Tooling and Decision. Each provides a distinct capability through an explicit interface. Together they enable models, decision engines and accountable people to pursue organizational objectives through governed action.

Five system-level failure mechanisms identify the capabilities that this transition requires. Strategic drift calls for alignment between accumulated decisions and authorized objectives. False coherence calls for explicit treatment of contradictory evidence. Productivity theater and convergence toward the average call for outcome measurement and the preservation of differentiated judgment. Unowned decisions call for enforceable authority; decision hacking calls for an independent execution boundary. Research on collective diversity, conflicting evidence, human oversight and agent security supports these requirements (Doshi and Hauser, 2024; Hou et al., 2024; Green, 2022; Debenedetti et al., 2024). Section 3.1 develops the mechanisms and distinguishes the established evidence from their proposed organizational consequences. The DIF integrates the resulting requirements so that organizations can extend AI authority as their decision infrastructure matures.

The DIF advances research in three respects. First, it connects human--AI decision structures and sociotechnical control through governed decision capability, distinguishing model capability from system authority. Second, it specifies five complementary functions and derives conditions under which their interfaces expand or restrict action eligibility. Third, it defines a governed delegation frontier and a contingent progression of decision authority, linking architectural development to organizational value, risk and cost. Together these contributions establish a theory-guided design for extending AI from assistance to accountable action.

\section{Theoretical foundations: from individual assistance to organizational decision capability}\label{theoretical-foundations-from-individual-assistance-to-organizational-decision-capability}

\subsection{AI as a means of organizing decisions}\label{ai-as-a-means-of-organizing-decisions}

Organizational decisions depend on the distribution of knowledge, attention and authority. A person who decides when to replenish inventory draws on knowledge of demand, supplier reliability, available capital and service commitments. Much of that information resides outside the individual\textquotesingle s immediate task. The organization supplies it through information systems, procedures and relationships with other decision-makers. AI changes the cost and speed with which these resources can be assembled, interpreted and used.

The distribution of decision authority between humans and algorithms is a matter of organizational design (Shrestha et al., 2019). Strategic decision-making offers opportunities to combine the capabilities of humans and AI (Trunk et al., 2020). The DIF builds on these insights by making the conditions of delegation explicit at the level of an action. Decision rights specify who may commit the organization; decision infrastructure specifies whether that right can be exercised with adequate evidence, within current constraints and through an authorized mechanism.

The automation--augmentation paradox further explains why an organization needs a common decision infrastructure. Automation and augmentation affect each other over time (Raisch and Krakowski, 2021). Automating routine decisions changes the experience available to people who handle exceptions. Augmenting those people changes the quality and range of decisions that can subsequently be automated. A decision architecture must therefore support both modes and preserve an organizational record of what the system learns from their interaction.

Recent dual-case research in TFSC connects situated-AI capability development with changes in organizational knowledge and management experience (Pi et al., 2026). This supports examining the organization in which AI is embedded, while the DIF specifies the conditions of action within that setting. The implication is that the scope of AI delegation should vary by decision class and by instance. A class consists of recurring decisions with a common purpose, decision rights and constraints, such as allocating inventory across stores or confirming a service commitment. An individual instance belongs to that class but can require a different authority level because its evidence, consequences or uncertainty differ. This distinction allows an organization to build reusable infrastructure while retaining discretion over individual cases.

\subsection{Knowledge, context and the validity of action}\label{knowledge-context-and-the-validity-of-action}

Organizations acquire a decision capability when information can be used repeatedly for a purpose under known conditions. Trustworthy AI depends on the governance of data throughout its life cycle (Janssen et al., 2020). This connection becomes particularly consequential for GenAI because language models can interpret information from several systems and convert it into recommendations. The interpretation must retain the meaning, origin and validity of the information that supports action.

Evidence that a language model can access is wider than evidence that a decision requires. Model performance varies with the position of relevant information within long inputs (Liu et al., 2024). Preliminary findings in generative personalization suggest that relevant situational information improves response appropriateness, while irrelevant context can interfere with it (Askour et al., 2026). Although personalization is a narrower setting, these findings motivate a distinction between information availability and decision-context sufficiency.

Time introduces a further distinction. A supplier commitment may be valid when a recommendation is prepared and change before the purchase order executes. Evidence available at decision time can lose its validity before execution. A proposed design for controlled decision streams uses persistent records indexed by conditions that trigger reconsideration (Merimi et al., 2026). Persistent, provenance-linked state across sessions has also been proposed for document intelligence (Bakkali et al., 2026). The DIF brings these technical design concepts into a governance architecture in which organizations can establish how information becomes actionable, when it remains valid and who can resolve uncertainty.

We distinguish two informational capabilities. Truth establishes which claims may serve as evidence, given their scope and validity. Context establishes which evidence, objectives and constraints are sufficient for a particular decision. The distinction allows an organization to invest in shared evidence once, then construct different situations for different decisions without duplicating the evidence itself.

\subsection{Human authority, collective learning and system control}\label{human-authority-collective-learning-and-system-control}

Human authority must be supported by the information and mechanisms through which it can be exercised. Meaningful human control requires responsiveness to human reasons and traceability to responsible people (Santoni de Sio and van den Hoven, 2018). Accountability is a relationship of answerability to a forum able to question and judge conduct (Novelli et al., 2024). For a consequential AI-supported decision, these perspectives imply that an owner needs access to evidence, feasible alternatives, decision rights and the capacity to intervene.

System safety supplies a complementary explanation of why these capabilities must interact. Safety resides in the sociotechnical system and its control relationships (Dobbe, 2022). Interactions, feedback and emergent effects therefore matter to AI governance (Kolt et al., 2025). A system can use accurate components and still produce an undesirable collective outcome when their objectives, information or authorities are inconsistent. The appropriate object of control is therefore the decision process across its stages and organizational boundaries.

Learning gives these control relationships an additional purpose. Substituting machine learning for human decision-making may alter organizational learning (Balasubramanian et al., 2022). The architecture developed here preserves a record of choices, exceptions and outcomes so that experience can inform subsequent action. Its premise is that a decision system should improve through changes in evidence, context, tools and governing rules that responsible people can inspect and authorize.

\subsection{Positioning the architectural contribution}\label{positioning-the-architectural-contribution}

The NIST AI Risk Management Framework specifies governance, mapping, measurement and management functions (NIST, 2023). Its GenAI profile identifies risks and recommended practices (Autio et al., 2024). ISO/IEC 42001 specifies requirements for an AI management system (ISO/IEC, 2023). The EU AI Act establishes obligations for applicable AI systems, including human oversight requirements for high-risk systems (European Union, 2024). These instruments address institutional responsibilities and risk-management practices at broader scopes than the decision class.

Research on governance of GenAI examines the range of instruments available and their interaction (Janssen, 2025; Taeihagh, 2025). Recent work in TFSC also situates the organizational governance of emerging technologies within wider technological change. A layered conceptual model situates the regulation of technology convergence within the evolution of innovation ecosystems (Siaw and Amankwah-Amoah, 2026). The DIF examines a different object: the organizational infrastructure required to exercise delegated AI authority over consequential actions.

Decision intelligence itself has established antecedents. Strategic decision intelligence depends on the fit between the intelligence requirements of a decision and the organizational capacity to process intelligence (Moser et al., 2021). Strategic decision methodologies and software architectures also integrate decision intelligence with data science (Pratt et al., 2023). These studies motivate the separation of evidence and situated judgment in the DIF. The present model extends that question to recurring consequential actions, for which the validity of evidence and authority must be established at execution.

The closest recent architectural contribution identified in this synthesis is the Governed Cognitive Enterprise Architecture (GCEA) (Agrawal and Tambe, 2026). Its six layers integrate knowledge memory, decision intelligence, bounded agentic execution, governance and organizational evolution under a human accountability boundary. It also specifies a decision lifecycle and maturity model. The DIF shares the integration of knowledge, authority, action and feedback. Its distinct analytical emphasis is the decision class and the conditions of authorization for each instance within that class. Evidence contracts and Decision Context Packages distinguish admissible claims from information sufficient for a particular action. The model specifies how a change in either condition can restrict an existing delegation before execution, and formulates testable claims about the value and complementarity of these capabilities. This narrower contribution is compatible with GCEA as an enterprise reference architecture; its incremental explanatory value requires comparative testing.

Singapore's Model AI Governance Framework for Agentic AI also advances risk assessment, bounded agency and human accountability (IMDA, 2026). The DIF complements that policy direction by specifying the artifacts through which organizations can connect evidence and contextual validity to an action's clearance and measured consequences.

Organizational complementarity supplies a mechanism for the proposed relationship. Investments in interdependent practices can increase the returns to other practices, as formalized in research on fit and supermodularity (Milgrom and Roberts, 1995). A decision infrastructure creates a particular instance of this problem: reliable evidence has limited operational value when the system cannot establish its relevance or exercise legitimate authority. Section 5 develops the conditions under which this interaction expands action eligibility. Whether it also increases net organizational value depends on the costs and consequences of using the additional authority.

Established decision and process management standards also provide relevant implementation mechanisms. Decision Model and Notation (DMN) represents decision requirements and reusable decision logic; Business Process Model and Notation (BPMN) represents the processes in which decisions occur (OMG, 2024; OMG, 2014). These mechanisms can express and enforce many DIF rules. The contribution of DIF concerns the capability relationships, the validity of authorization as circumstances change and the conditions for expanding delegation across a decision class. It does not require a competing process or decision notation.

Recent TFSC research connects AI capabilities to new business models through a synthesis of the literature (Madanaguli et al., 2024), and integrates the exploration, management and strategic development of breakthrough innovations in a layered conceptual framework (Huang et al., 2025). The present study locates a related question at the organizational decision interface: how does the development of complementary capabilities translate technological potential into the legitimate capacity to act? That question calls for a model of dependencies and measurable consequences rather than a catalog of implementation practices. Sociotechnical analysis of AI implementation and scaling establishes organizational conditions for extending AI across firms (Haefner et al., 2023). A capability-based account of regulatory orchestration in immersive retail connects governance to innovation-system functions (Pizzichini et al., 2026). The DIF complements these accounts by specifying clearance at the decision instance and the conditions under which class-level authority can expand.

Table 1 separates the explanatory contributions of these foundations from the architectural question pursued here. The DIF integrates their implications at the point where an organization authorizes a decision. Its novelty claim concerns this proposed composition, the contracts between layers and the conditions for increasing authority. The individual mechanisms have antecedents in the literatures from which they are derived.

\textbf{Table 1.} Theoretical foundations and the architectural contribution.

\begingroup\small
\begin{longtable}[]{@{}
  >{\raggedright\arraybackslash}p{(\columnwidth - 4\tabcolsep) * \real{0.2550}}
  >{\raggedright\arraybackslash}p{(\columnwidth - 4\tabcolsep) * \real{0.3478}}
  >{\raggedright\arraybackslash}p{(\columnwidth - 4\tabcolsep) * \real{0.3972}}@{}}
\toprule\noalign{}
\begin{minipage}[b]{\linewidth}\raggedright
\textbf{Foundation}
\end{minipage} & \begin{minipage}[b]{\linewidth}\raggedright
\textbf{Contribution of prior work}
\end{minipage} & \begin{minipage}[b]{\linewidth}\raggedright
\textbf{DIF specification}
\end{minipage} \\
\midrule\noalign{}
\endhead
\bottomrule\noalign{}
\endlastfoot
\textbf{Organizational decisions (Shrestha et al., 2019; Trunk et al., 2020)} & Structures for combining human and AI judgment & Decision class, instance and revisable authority boundary \\
\textbf{Automation and learning (Raisch and Krakowski, 2021; Balasubramanian et al., 2022)} & Interdependence of augmentation, automation and learning & Shared infrastructure and outcome feedback \\
\textbf{Data governance and contextual information (Janssen et al., 2020; Liu et al., 2024)} & Reliable data and effective use of information & Evidence contracts and context sufficiency \\
\textbf{Accountability and human control (Novelli et al., 2024; Santoni de Sio and van den Hoven, 2018)} & Answerability, responsiveness and traceability & Named rights, intervention and reconstructable records \\
\textbf{System safety and governance (Dobbe, 2022; Janssen, 2025; NIST, 2023)} & Control relationships, feedback and governance functions & Enforced dependencies at action authorization \\
\end{longtable}
\endgroup

Table 2 compares the proposed explanatory unit with related approaches. A capability described by one approach may be implemented in another; the comparison concerns their explicit analytical emphasis rather than exclusive ownership of a function.

\textbf{Table 2.} Positioning DIF relative to established decision and governance approaches.

\begingroup\small
\begin{longtable}[]{@{}
  >{\raggedright\arraybackslash}p{(\columnwidth - 4\tabcolsep) * \real{0.2550}}
  >{\raggedright\arraybackslash}p{(\columnwidth - 4\tabcolsep) * \real{0.3478}}
  >{\raggedright\arraybackslash}p{(\columnwidth - 4\tabcolsep) * \real{0.3972}}@{}}
\toprule\noalign{}
\begin{minipage}[b]{\linewidth}\raggedright
\textbf{Approach}
\end{minipage} & \begin{minipage}[b]{\linewidth}\raggedright
\textbf{Primary contribution}
\end{minipage} & \begin{minipage}[b]{\linewidth}\raggedright
\textbf{Question addressed by DIF}
\end{minipage} \\
\midrule\noalign{}
\endhead
\bottomrule\noalign{}
\endlastfoot
\textbf{Human--AI decision structures (Shrestha et al., 2019)} & Allocation and combination of human and algorithmic judgment & What conditions permit a given allocation to be exercised and revised? \\
\textbf{Decision intelligence (Moser et al., 2021; Pratt et al., 2023)} & Fit between intelligence requirements and processing capacity; decision methodologies & When does available intelligence become sufficient evidence and context for a consequential action? \\
\textbf{DMN and BPMN (OMG, 2024; OMG, 2014)} & Explicit decision logic and process execution models & How can class-level clearance depend on current evidence, authority and execution contracts? \\
\textbf{System safety (Dobbe, 2022); AI governance (NIST, 2023; IMDA, 2026)} & Control structures, risk management, bounded agency and oversight & How can organizations evaluate useful delegation within risk, cost and authority constraints? \\
\textbf{GCEA (Agrawal and Tambe, 2026)} & Integrated enterprise architecture, accountability, assurance and maturity & How do improvements in specific class-level capabilities affect eligibility and the delegation frontier? \\
\end{longtable}
\endgroup

\section{Conceptual research design}\label{conceptual-research-design}

We develop a conceptual model through theory synthesis and specification of relationships between constructs (Jaakkola, 2020). The object of explanation is the capacity of organizations to exercise progressively greater AI-supported decision authority while maintaining accountability and evaluating outcomes. The starting architecture consists of five layers formulated for organizational decision support. We develop that architecture into a conceptual model by connecting its constructs to published research and specifying the mechanisms through which the layers contribute to governed decision capability.

The synthesis assigns a distinct role to each literature. Organizational decision research provides the unit of delegation and the relationship between human and machine authority. Data governance and research on model context establish the informational conditions for action. Meaningful human control and accountability specify the conditions under which delegation remains attributable and contestable. System safety provides the logic of enforceable constraints and feedback. Research on organizational learning explains why outcomes must inform future decisions. Governance standards and regulation serve as institutional reference points rather than evidence that a particular architecture produces superior outcomes.

The derivation begins with a decision class rather than a technology stack. A recurring consequential decision requires evidence on which an action can rest, an interpretation of the current situation, legitimate authority to commit the organization, an operation that enforces that authority, and a process that evaluates the result. We group the requirements by the object governed, then test whether combining objects would obscure a distinct failure condition. This yields five functions and the interfaces through which they depend on each other. Table 1 identifies their theoretical foundations; Sections 4 and 5 specify their contracts and consequences.

Three criteria guide the decomposition. Functional distinction requires a layer to produce an artifact that other layers can consume. Dependency requires the absence or inadequacy of that artifact to change the conditions under which a downstream function can operate. Evaluability requires the function to admit a distinct measure and an identifiable comparison. The Truth--Context distinction meets these criteria because a valid fact can be irrelevant to an action, while a relevant claim can be inadmissible. The People--Tooling distinction separates a legitimate right from the technical ability to enforce it. The Decision Layer adds coordination and outcome learning across instances, which can remain absent even when individual actions are authorized and correctly executed.

The five functions form a proposed sufficient decomposition for expressing the specified governance relationships, rather than a proof that five technical components are necessary or exhaustive. A single service may implement evidence and context contracts; human authority can cut across every layer; and several organizations may federate execution. Conceptual adequacy is assessed through separability of the functions, traceability of each requirement to an interface, consistency of their logical dependencies, and counterexamples to alternative arrangements. Section 5 performs this analytical assessment and derives conditional results. Section 6 applies the architecture to a constructed case; its numerical example illustrates the derivation rather than measuring an implementation.

The selection of research is purposive and theory-driven. It brings together foundational and recent work relevant to the mechanisms being specified; it does not constitute an exhaustive systematic review. We distinguish established findings in prior research from the proposed relationships between constructs. The propositions remain untested. The examples illustrate the architecture and do not represent observed organizational cases.

The scope is recurring, data-dependent decisions for which an organization can identify an objective, feasible actions, decision rights and observable consequences. High-stakes denotes decisions with material consequences for an organization or affected parties, including financial exposure, service continuity, safety or rights. It is an analytical definition rather than a determination of regulatory classification. Decisions governed by mandatory professional judgment, legal prohibitions or non-delegable authority retain those restrictions throughout the framework.

\subsection{System-level decision failures and architectural requirements}\label{system-level-decision-failures-and-architectural-requirements}

The transition from individual assistance to governed organizational decisions changes the scale at which AI capability must be evaluated. Research establishes mechanisms through which model behavior, human reliance and automated execution affect decisions. The five failure categories below extend those mechanisms to repeated organizational action. Each establishes a requirement for the DIF. The categories may interact, and their prevalence and causal effects at organizational scale remain empirical questions. Figure 1 connects the evidence to the proposed mechanisms and architectural responses.

\begin{figure}[!htbp]
\centering
\includegraphics[width=\linewidth,height=0.76\textheight,keepaspectratio]{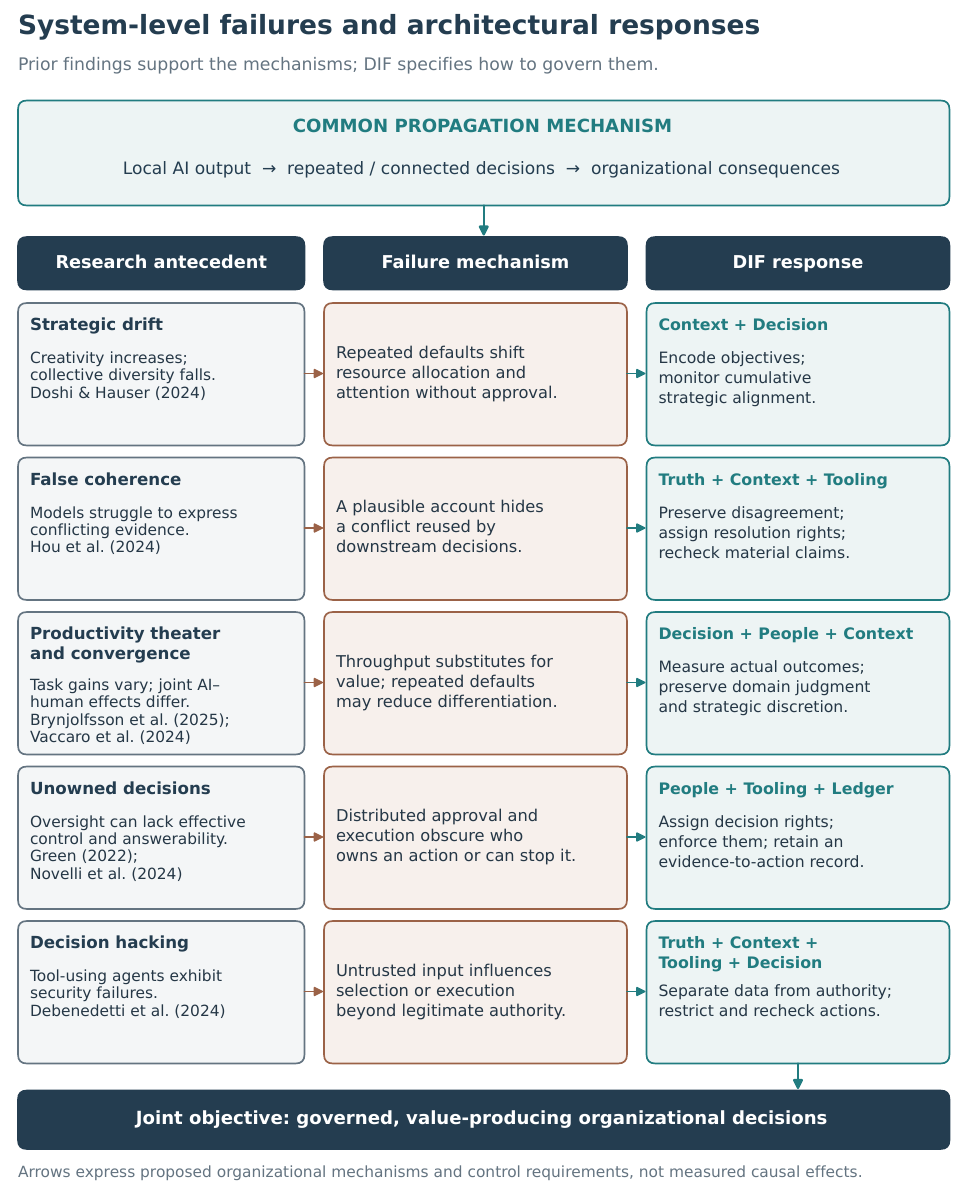}
\caption{Evidence-grounded pathways from local AI behavior to system-level failures and DIF design requirements. The antecedents derive from prior research; the organizational pathways and architectural responses are proposed mechanisms. The diagram is conceptual, not an empirical causal model. Rendered with Matplotlib using ChatGPT (OpenAI, GPT-6.2)-assisted code.}
\label{fig:1}
\end{figure}

\subsubsection{Strategic drift: preserving organizational direction}\label{strategic-drift-preserving-organizational-direction}

Strategic drift is an unapproved change in realized organizational direction through accumulated decisions. Organizational learning depends on the range of actions through which firms encounter and interpret their environment; substituting machine learning for human decisions can change that process (Balasubramanian et al., 2022). In a writing experiment, GenAI access improved individually assessed creativity while reducing diversity across outputs (Doshi and Hauser, 2024). These results establish a mechanism of convergence at the task level. They motivate, but do not establish, the corresponding organizational effect.

Consider a service organization that repeatedly favors cases for which a model can formulate quick responses. Each response may satisfy its local service target, yet the cumulative allocation of attention may move away from complex cases central to the organization's strategy. The Goal \& Guardrail Lens expresses current priorities and permitted trade-offs in the decision context. The Decision Layer evaluates the resulting distribution of commitments against those priorities. A persistent divergence initiates review by the outcome owner, who can revise direction explicitly or correct the decision policy. The architectural requirement is therefore the capacity to govern aggregate direction while retaining the benefits of local AI assistance.

\subsubsection{False coherence: preserving the evidentiary basis of action}\label{false-coherence-preserving-the-evidentiary-basis-of-action}

False coherence occurs when a plausible representation conceals material disagreement between claims. Models evaluated on conflicting retrieved passages struggled to represent the disagreement, particularly when identifying it required reasoning (Hou et al., 2024). Epistemic risk also varies with the importance and verifiability of chatbot responses (Hannigan et al., 2024). Together these findings establish why a fluent account cannot substitute for an inspectable evidentiary record. The proposed organizational mechanism is the reuse of an apparently resolved claim across downstream decisions.

A warehouse count and a planning service may report incompatible availability. Selecting one number without recording the disagreement can lead several teams to commit the same stock. The Truth Layer publishes the competing claims with provenance, scope and validity, and applies a documented resolution rule. Context determines whether the discrepancy matters to a particular decision. Tooling and the Decision Layer enforce the resulting restriction at commitment. This design makes uncertainty operational: evidence can support decisions within its valid scope while unresolved material conflicts trigger verification or escalation. The capability to share decision-grade knowledge increases with the organization's ability to preserve disagreement and resolve it through accountable procedures.

\subsubsection{Productivity theater and convergence toward the average: governing value}\label{productivity-theater-and-convergence-toward-the-average-governing-value}

Productivity theater denotes an increase in measured activity without a commensurate improvement in the intended outcome. Convergence toward the average denotes a loss of differentiated judgment or output diversity through repeated use of common model defaults. A meta-analysis of 106 experiments found that human--AI combinations outperformed humans alone on average but underperformed the better of human or AI alone (Vaccaro et al., 2024). Creative writing experiments likewise show a tension between individual improvement and collective diversity (Doshi and Hauser, 2024). Together with the productivity gains documented in Section 1, these findings motivate the distinction between task performance and organizational value. They do not measure organizational productivity theater.

The DIF uses those findings to distinguish throughput from outcome attainment. In a service workflow, more resolved tickets may coexist with repeated contacts, deteriorating commitments or avoidable costs. The Decision Layer connects actions to subsequent results and evaluates net decision value against a relevant alternative. The Context Layer supplies strategic priorities and domain constraints; the People Layer protects expertise through review of exceptions and authorized discretion. Together these capabilities direct the gains from AI assistance toward outcomes the organization values, while preserving the capacity to learn from unusual cases.

\subsubsection{Unowned decisions: making delegated authority enforceable}\label{unowned-decisions-making-delegated-authority-enforceable}

Unowned decisions occur when responsibility for an action, its justification or intervention cannot be established. Accountability requires an actor who can answer to a forum able to question and judge conduct (Novelli et al., 2024). Human oversight policies can create a false assurance of accountability when reviewers lack the capacity to evaluate the underlying system (Green, 2022). Responsibility may also fall on a human operator with limited control over the automated process (Elish, 2019). These accounts identify the conditions under which nominal oversight diverges from effective authority.

A recommendation may pass from a model to an employee, an approval service and an execution engine. Without a common decision record, the parties can lack a shared account of the evidence, the applicable rights and the action taken. The People Layer assigns responsibility for outcomes, workflows and system behavior and specifies who can approve, override or stop a decision. Tooling enforces those rights and the Decision \& Work Ledger retains their exercise. The arrangement gives authorized actors the information and means needed to intervene. It also allows the organization to delegate routine choices while preserving answerability for their consequences.

\subsubsection{Decision hacking: preserving the integrity of delegated action}\label{decision-hacking-preserving-the-integrity-of-delegated-action}

Decision hacking denotes attempted manipulation of an organizational decision by introducing content that influences an AI system beyond the legitimate authority of its source. Indirect prompt injection demonstrates that untrusted material can alter the behavior of integrated language-model applications (Greshake et al., 2023). A benchmark comprising 97 agent tasks and 629 security test cases identifies limitations in existing agent defenses and task performance (Debenedetti et al., 2024). These results establish a technical vulnerability at the boundary between information and instruction. The organizational consequence depends on the authority and tools available to the affected workflow.

The DIF assigns external content an evidentiary role without granting it decision rights. Truth and Context preserve provenance and establish the relevance of claims. The People Layer specifies permissible operations; Tooling enforces them through an execution boundary independent of model-generated recommendations. The Decision Layer applies the joint clearance rule at commitment and routes anomalies for review. These controls reduce the authority exposed to untrusted inputs and create an auditable basis for security testing. Their effectiveness against evolving threats requires continued evaluation.

The five mechanisms establish complementary requirements rather than isolated remedies. A contradiction may alter strategic direction, a compromised input may trigger an unauthorized action, and an untraceable action may prevent learning from either event. The architecture therefore connects evidence, situation, authority, execution and outcome evaluation at the decision instance. Table 3 summarizes the capabilities that address the five mechanisms. Their interfaces establish the basis for the framework developed in Section 4.

Table 3. System-level design requirements and expected contributions.

\begingroup\small
\begin{longtable}[]{@{}
  >{\raggedright\arraybackslash}p{(\columnwidth - 4\tabcolsep) * \real{0.2550}}
  >{\raggedright\arraybackslash}p{(\columnwidth - 4\tabcolsep) * \real{0.3478}}
  >{\raggedright\arraybackslash}p{(\columnwidth - 4\tabcolsep) * \real{0.3972}}@{}}
\toprule\noalign{}
\begin{minipage}[b]{\linewidth}\raggedright
\textbf{Design requirement}
\end{minipage} & \begin{minipage}[b]{\linewidth}\raggedright
\textbf{Primary capability}
\end{minipage} & \begin{minipage}[b]{\linewidth}\raggedright
\textbf{Expected organizational contribution}
\end{minipage} \\
\midrule\noalign{}
\endhead
\bottomrule\noalign{}
\endlastfoot
\textbf{Preserve strategic direction (strategic drift)} & Context + Decision & Explicit priorities; monitoring of aggregate direction \\
\textbf{Preserve conflicting evidence (false coherence)} & Truth + Context & Traceable evidence; meaningful resolution of disagreement \\
\textbf{Convert work into outcomes (productivity theater)} & Decision + People & Outcome evaluation and retained domain competence \\
\textbf{Maintain answerability (unowned decisions)} & People + ledger & Reconstructable decisions and effective intervention \\
\textbf{Bound external influence (decision hacking)} & Tooling + Truth + Decision & Independent execution checks and restricted permissions \\
\end{longtable}
\endgroup

\section{The Decision Intelligence Framework}\label{the-decision-intelligence-framework}

\subsection{The decision class as an architectural unit}\label{the-decision-class-as-an-architectural-unit}

The DIF specifies a decision system of models, decision engines, rules and accountable people that pursues a stated outcome through actions supported by evidence and bounded by delegated authority. A decision class defines the common purpose, affected entities, relevant evidence, permitted actions, approval rules, and measures of success and harm. It also defines which conditions make a decision eligible for automated execution.

A decision instance is one application of the class to a situation at a particular time. Its record links the objective and constraints, the evidence used, the options considered, the authorization, the executed action and subsequent outcomes. A record persists when a decision remains open, allowing a change in evidence or authority to affect a decision before execution. The outcome trajectory records the sequence of decisions and effects through which the system pursues its objective.

The three units answer different governance questions. The decision class establishes the rules and investment required for repeated activity. The instance establishes whether a particular action satisfies those rules. The trajectory establishes whether the accumulated actions advance the objective and whether their effects remain acceptable. This distinction provides a way to evaluate a system whose individual decisions appear satisfactory while its aggregate outcomes diverge from organizational or public interests.

\subsection{Five layers and their dependencies}\label{five-layers-and-their-dependencies}

The layers correspond to five capabilities: epistemic integrity, situational adequacy, accountable authority, controlled execution and outcome-directed coordination. Figure 2 presents their interfaces. Truth provides evidence; Context selects and qualifies it for a purpose; People determines who may act and under which conditions; Tooling provides the mechanisms through which authority becomes enforceable; Decision coordinates their use and evaluates results. Feedback carries new knowledge, changes in circumstances and outcome evidence to the relevant layer.

\begin{figure}[!htbp]
\centering
\includegraphics[width=\linewidth,height=0.76\textheight,keepaspectratio]{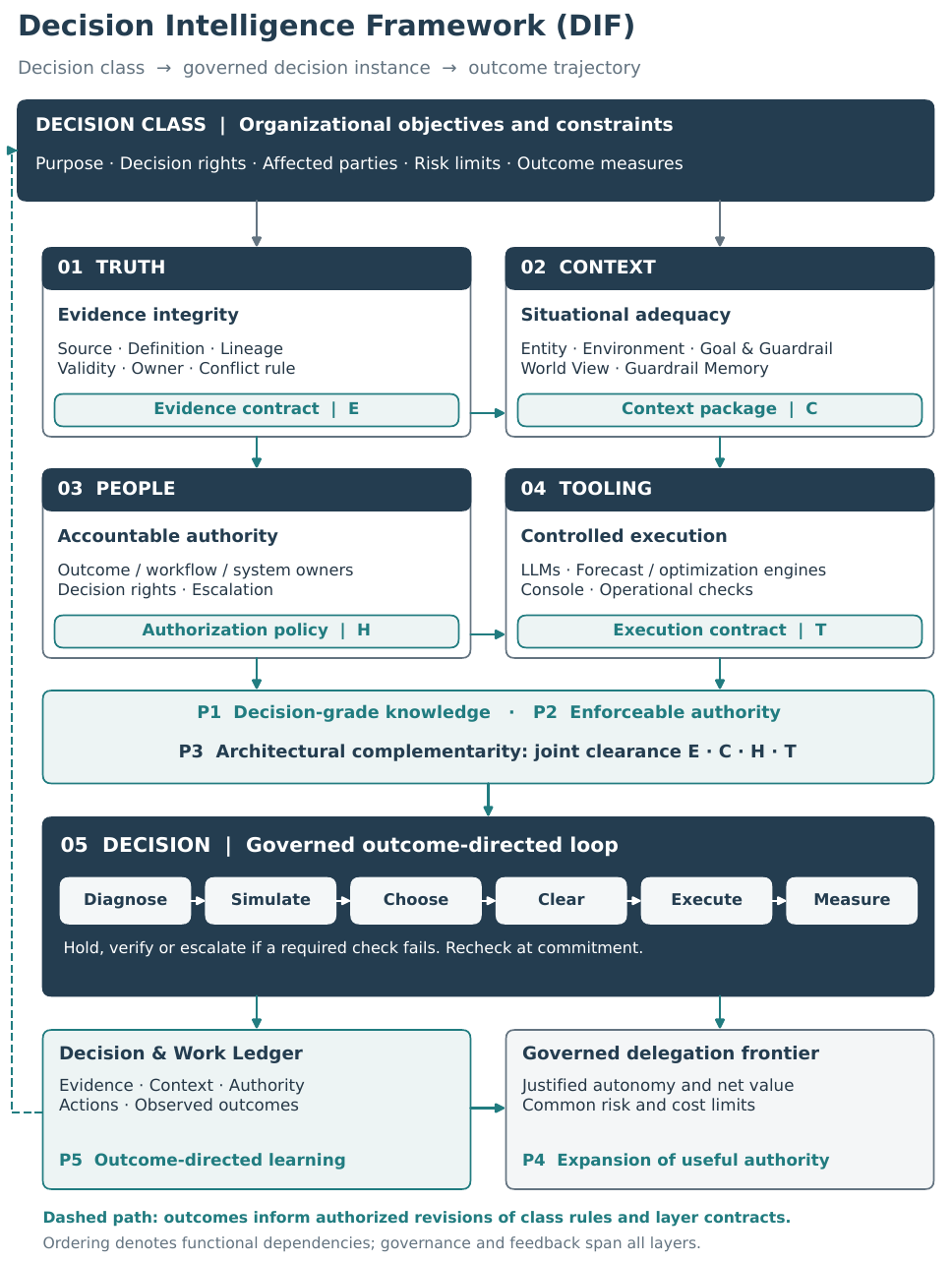}
\caption{The Decision Intelligence Framework. Decision-class objectives and constraints govern four complementary capabilities; their contracts meet at the Decision Layer, where joint clearance precedes action. Persistent records connect outcomes to authorized revisions and the delegation frontier evaluates justified autonomy under common constraints. P1--P5 denote the five propositions. Conceptual diagram rendered with Matplotlib using ChatGPT (OpenAI, GPT-6.2)-assisted code; no empirical data depicted.}
\label{fig:2}
\end{figure}

The ordering is functional. For a consequential action, the system must establish admissible evidence, sufficient context, valid authority and an execution path that can enforce the relevant constraints. Human authorities already exist while evidence infrastructure is designed; they own definitions, policies and risk tolerances from the start. Thus the People Layer governs the design of all layers even though its decision-specific authorization consumes their informational outputs. The architecture allows concurrent development, iteration and federation. Its testable claim concerns the dependencies at authorization, rather than an exclusive chronology of organizational change.

These interfaces define dependencies at authorization. They allow concurrent investment, shared services and different implementation sequences, while requiring the relevant capabilities to be operational before delegated action proceeds.

\subsection{Layer 1: Truth, the infrastructure of evidence}\label{layer-1-truth-the-infrastructure-of-evidence}

The Truth Layer gives organizational knowledge an operational form. It publishes decision-grade facts with explicit definitions, sources, freshness rules, lineage, owners and contradiction rules. A decision-grade fact is a claim whose conditions of use are stated and whose supporting evidence can be inspected. The term truth denotes a governance status for evidence, not certainty about the world. Estimates, forecasts and disputed claims retain their distinct status.

These properties serve complementary functions. The definition specifies what the claim means and the domain in which it holds. The source identifies the system or person authorized to publish it. Freshness and validity indicate when it can support an action. Lineage identifies the observations and transformations from which it derives. Ownership names the party responsible for its maintenance. The contradiction rule determines what happens when claims about the same state conflict.

The layer establishes contracts between systems of record and their consumers. A finance service may publish the cost basis for a price decision, while an inventory service publishes quantity available for a defined period. Both facts can be reused across decision classes. Their definitions remain explicit when they cross functions. Derived facts retain links to inputs so that corrections can propagate to dependent claims and affected decisions.

Contradictions are treated as information about the decision situation. A discrepancy between a warehouse count and a planning system may change the feasible set of customer commitments. The importance and verifiability of truthfulness differ across chatbot tasks (Hannigan et al., 2024). Data governance supplies a foundation for trustworthy AI (Janssen et al., 2020). The DIF operationalizes these concerns by specifying source precedence where justified, preserving unresolved disagreement where it matters and routing it to an owner. Material unresolved contradictions restrict the authority of the affected decision until the required evidence is available.

Time belongs in the evidence contract. A fact has an observation or effective time, a time of recording or verification, and a period during which the decision class accepts it as valid. The acceptance period can differ by action. A quarterly product classification and an inventory reservation require different verification frequencies. Updates affecting open decisions need to reach those decisions before action becomes irrevocable, as proposed in preliminary technical work (Merimi et al., 2026). The Truth Layer supplies the provenance and temporal conditions necessary for that routing.

The Decision \& Work Ledger provides persistent organizational state across the five layers. Its evidence component records versions, provenance and contradictions. Its decision component records references to the evidence used, the context version, authorization, action and outcome. The ledger may be federated across existing systems; a common identifier and auditable relationships allow the organization to reconstruct a decision without placing all information in one database. Data minimization, access restrictions and retention policies apply to both components.

Evidence quality can be assessed through the share of consequential decisions supported by admissible evidence, material contradictions detected before execution and reversals attributable to evidence defects. Verification latency, stewardship workload and unnecessary holds measure the cost. Independent audits of source accuracy and conflict resolution distinguish actual integrity from recorded compliance.

\subsection{Layer 2: Context, the construction of the decision situation}\label{layer-2-context-the-construction-of-the-decision-situation}

The Context Layer makes the organization\textquotesingle s knowledge relevant to an action. A Decision Context Package (DCP) is a versioned, time-aware specification of the facts, history, objectives, constraints and signals required for a class of decisions. It defines required fields and conditions for sufficiency. Each instance receives an approved package assembled from the evidence and current situation rather than an unbounded collection of available information.

Five packages define complementary views of the decision situation. The Entity Intelligence Profile describes the subject of the decision, including relevant history and open commitments. The Environment Blueprint describes the system on which the action operates, including dependencies and physical or organizational constraints. The Goal \& Guardrail Lens expresses strategic priorities, authorized objectives and limits. World View captures internal and external developments relevant to the action horizon. Guardrail Memory makes lessons from prior incidents available as versioned checks and escalation rules.

Table 4. The five Decision Context Packages.

\begingroup\small
\begin{longtable}[]{@{}
  >{\raggedright\arraybackslash}p{(\columnwidth - 4\tabcolsep) * \real{0.2550}}
  >{\raggedright\arraybackslash}p{(\columnwidth - 4\tabcolsep) * \real{0.3478}}
  >{\raggedright\arraybackslash}p{(\columnwidth - 4\tabcolsep) * \real{0.3972}}@{}}
\toprule\noalign{}
\begin{minipage}[b]{\linewidth}\raggedright
\textbf{Package}
\end{minipage} & \begin{minipage}[b]{\linewidth}\raggedright
\textbf{Information supplied}
\end{minipage} & \begin{minipage}[b]{\linewidth}\raggedright
\textbf{Illustrative service commitment}
\end{minipage} \\
\midrule\noalign{}
\endhead
\bottomrule\noalign{}
\endlastfoot
\textbf{Entity Intelligence Profile} & Identity, relevant history, preferences, commitments & Customer obligations and open orders \\
\textbf{Environment Blueprint} & Components, relationships, capacity, dependencies & Fulfillment network and delivery constraints \\
\textbf{Goal \& Guardrail Lens} & Objective, priorities, policies, limits & Service target, cost limit, fairness and contract conditions \\
\textbf{World View} & Time-stamped events, effective periods, impact & Route disruption or planned system outage \\
\textbf{Guardrail Memory} & Validated lessons, triggers, checks, owners & Prior exception pattern and required verification \\
\end{longtable}
\endgroup

The packages are designed for the action under consideration. A delivery commitment requires stock, reservation status, transport capacity, customer commitments and current disruptions. A pricing decision requires cost basis, demand estimates, contractual obligations and approved margin and fairness constraints. They may share entity and product facts while applying different sufficiency rules. The architecture preserves a common evidence base and permits context to vary by decision class and risk.

The Goal \& Guardrail Lens creates an interface between strategy and execution. Leadership defines which outcomes the class may pursue, how conflicting objectives are prioritized and which constraints remain binding. A model can propose revisions to these priorities; an authorized owner decides whether they change. Aggregate monitoring compares the resulting decisions with the declared direction, including service quality across customer groups, resource allocation and effects on stakeholders. A drift signal becomes a matter for explicit review rather than an implicit change in strategy.

World View extends context across time. A new regulation, a capacity disruption or a planned system outage can alter which actions remain feasible before underlying records are refreshed. The package records the event, its evidence status, effective period, affected decision classes and response conditions. Open decisions subscribe to relevant changes. Guardrail Memory complements this prospective capability with accumulated experience: a reviewed incident can produce a trigger, a revised constraint and a regression test. Each update has an owner, a version and a review condition so that obsolete protections can be removed deliberately.

Context sufficiency is contingent on the objective and uncertainty. Long model inputs do not necessarily improve the use of relevant information (Liu et al., 2024). Preliminary evidence from generative personalization suggests a context-sufficiency frontier (Askour et al., 2026). The DIF generalizes the design question to consequential decisions as a hypothesis: sufficient context provides the information needed to discriminate between feasible alternatives and establish authority, while additional information should justify its cost and privacy exposure.

\textbf{Proposition 1 (Decision-grade knowledge).} At fixed model capability and comparable decision-class conditions, workflows that combine versioned evidence contracts with explicit context sufficiency requirements will complete a greater share of independently assessed, evidence-grounded and feasible decisions than workflows using generic retrieval and context assembly. The difference should be greater when evidence changes between selection and execution or when relevant constraints span organizational functions.

Evaluation combines the evidence measures in Section 4.3 with omitted-constraint errors, objective alignment, context size and time to reach a decision. Tests should distinguish relevant information from the effect of simply providing more information. Maintenance cost, privacy exposure and missed atypical information are the main trade-offs. Context packages require an exception path for additional evidence.

\subsection{Layer 3: People, the allocation of decision authority}\label{layer-3-people-the-allocation-of-decision-authority}

The People Layer converts organizational responsibility into explicit decision rights. Its purpose is to make judgment available at the level where it matters and to assign authority to the people who can exercise it. An organization can distribute routine work to AI while preserving responsibility for the objectives, limits and consequences of that work.

The framework distinguishes three decision-class roles. The Decision Owner answers for the outcome and holds authority over the objective, risk tolerance and escalation conditions. The Workflow Owner answers for the operation of the process, including exceptions, handoffs and service continuity. The Model or Product Owner answers for the behavior of the AI-enabled system, including model and tool validation, monitoring and change management. A person may hold several roles in a small organization, subject to applicable separation-of-duty requirements. A decision instance identifies its accountable owner and the authorizing party or policy.

The roles are related but have different decision rights. A system owner may suspend a tool when its behavior becomes unreliable; that authority does not entitle the system owner to change the organization\textquotesingle s commercial objective. A workflow owner may manage routing and exceptions while remaining within the decision owner\textquotesingle s approval limits. Independent assurance, external oversight and mechanisms for affected parties to contest decisions can impose additional requirements. The three roles therefore constitute a minimum internal design, rather than an exhaustive allocation of legal responsibility.

Human oversight becomes meaningful when the person responsible has an intervention mechanism, relevant information and sufficient time to exercise authority. Policies that require human oversight without establishing the capacity to perform it offer limited protection (Green, 2022). Responsibility can fall on people with limited control over automated systems (Elish, 2019). Meaningful human control requires actions that track relevant human reasons and remain traceable to responsible actors (Santoni de Sio and van den Hoven, 2018). The DIF establishes these conditions through evidence access, decision rights, stop authority and an auditable record.

The layer also develops expertise. Research shows that the productivity effects of AI assistance differ across workers (Brynjolfsson et al., 2025). Experiments identify costs of overreliance on AI advice (Klingbeil et al., 2024); managerial decision research further identifies conditions that affect the evaluation of machine recommendations (Keding and Meissner, 2021; di Prisco and Dello Russo, 2026). Automation can alter the practice through which people maintain supervisory competence (Strauch, 2018). Training should therefore concentrate on domain judgment: evaluating evidence, comparing alternatives, identifying uncertainty, resolving exceptions and deciding when to intervene. The decision system supplies real cases for calibration and review. Employees retain opportunities to exercise unaided judgment in simulations or selected workflows when the maintenance of independent competence matters.

Measures include reconstruction accuracy, time to identify the authorized owner, justified override rates, exception resolution time and performance on periodic unaided or assisted judgment tests. Costs include training, review workload and organizational friction. The design should distribute authority in proportion to consequences and reserve individual approvals for cases in which they add value or are required.

\subsection{Layer 4: Tooling, the execution infrastructure}\label{layer-4-tooling-the-execution-infrastructure}

The Tooling Layer makes decision capability executable. It integrates methods suited to the decision: forecasting models estimate future states, optimization engines compare feasible allocations, simulation engines examine scenarios, and language models interpret unstructured information or coordinate tasks. Tool selection follows the decision\textquotesingle s informational and computational requirements. An optimization problem, for example, may require a solver to establish feasibility and quantify trade-offs; an LLM can translate the result into a recommendation and assemble its supporting explanation.

The Console is the logical control surface for AI-supported decisions. It provides people and agents with access to approved tools, evidence, decision records and authorization mechanisms. A common policy and execution boundary can be implemented across several interfaces, APIs or services. This definition preserves the original architecture\textquotesingle s unified work surface without requiring physical centralization or a single application.

Tool contracts specify accepted inputs, available operations, validation conditions, failure behavior, required permissions and the side effects of execution. A price service can publish a change within an authorized interval. An allocation engine can propose a feasible allocation without committing inventory. A separate execution service can reserve inventory after the required authorization. Distinguishing analytical capability from authority to act allows an organization to use powerful models without granting them the full authority of the workflows in which they operate.

The execution boundary applies policies independently of the model\textquotesingle s natural-language output. Instructions issued by authorized parties are distinguished from data received through documents, messages or websites. Retrieved content can influence LLM-integrated applications through indirect prompt injection (Greshake et al., 2023). Controlled tools reduce the authority available to such content by checking the identity, purpose, parameters, evidence and permission attached to a requested operation. This is a containment mechanism, whose effectiveness depends on the correctness and coverage of the policy enforcement implementation.

The Console records the requested operation, the decision identifier, the checks performed, the authorization and the result. Where an operation has consequential side effects, execution uses appropriate confirmation, duplicate-action protection and reconciliation with the system of record. The layer supports safe suspension and fallback when the relevant service becomes unavailable. Where reversal is impossible, it requires stronger clearance conditions before execution and defines a response for mitigation after execution.

\textbf{Proposition 2 (Enforceable decision authority).} For comparable decision classes, explicit decision rights, trained owners and an independently enforced execution boundary will increase the share of consequential decisions that are both correctly attributable and executed within authorized limits relative to workflows with informal ownership or model-mediated enforcement. The effect depends on effective intervention, complete coverage of consequential operations and timely resolution of exceptions.

Evaluation combines the ownership and intervention measures in Section 4.5 with execution success, unauthorized state changes, trace completeness and recovery time. Costs include integration, latency, assurance and maintenance. Tests must include legitimate actions incorrectly blocked, correlated service failures and attempted bypasses. Federation, fail-safe design and independent assurance can limit concentration of operational risk.

\subsection{Layer 5: Decision, the governed decision loop}\label{layer-5-decision-the-governed-decision-loop}

The Decision Layer converts the preceding capabilities into an organizational capacity to pursue outcomes. The decision system pursues goals through models, decision engines, rules and accountable people. It receives an outcome specification, a time horizon and delegated authority. It operates through the approved decision infrastructure until the outcome is achieved, the horizon expires or a condition requires escalation.

The decision system runs a six-stage loop. Diagnosis identifies the current state and the mechanisms that impede the objective. Simulation evaluates candidate actions under relevant assumptions and constraints. Selection compares their expected effects and uncertainty, then chooses an action or abstains. Execution applies the clearance conditions and invokes approved tools. Measurement records realized effects and compares them with the intended outcome and relevant safeguards. Escalation routes unresolved uncertainty, authority changes or adverse outcomes to the responsible owner. Escalation is available throughout the loop.

\begin{figure}[!htbp]
\centering
\includegraphics[width=\linewidth,height=0.76\textheight,keepaspectratio]{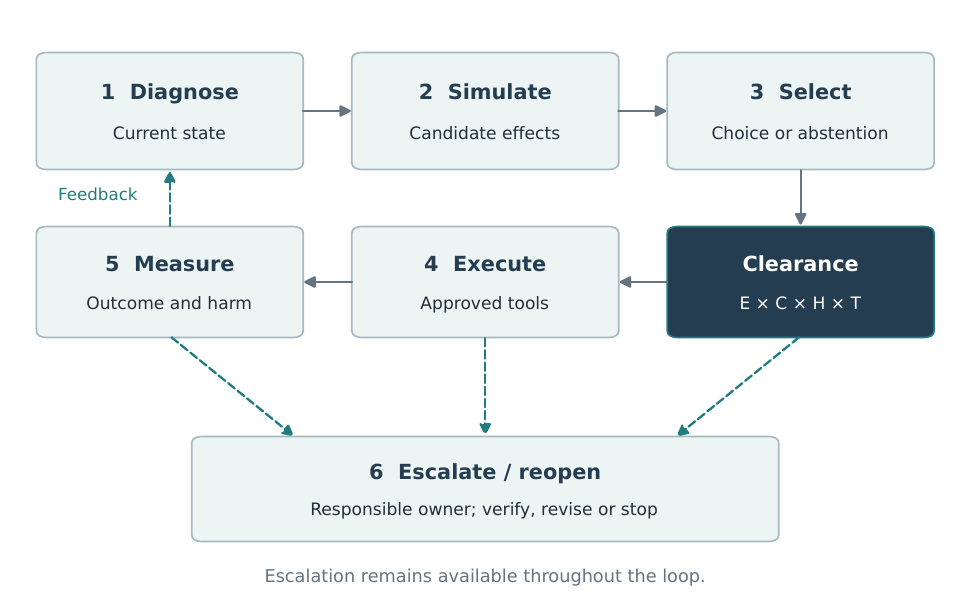}
\caption{The governed decision loop. Clearance precedes execution; feedback and escalation can reopen or redirect decisions. Conceptual diagram rendered with Matplotlib using ChatGPT (OpenAI, GPT-6.2)-assisted code; no empirical data depicted.}
\label{fig:3}
\end{figure}

The loop maintains the distinction between predictive and normative judgments. A forecasting model may estimate which action produces the highest expected revenue. The owner determines whether revenue can be traded against service quality, fairness, safety or long-term commitments. A solver may establish the feasibility of a proposed action; the system\textquotesingle s authorization mechanism determines whether that action falls within delegated authority. Uncertainty remains visible through ranges, assumptions and decision conditions appropriate to the method employed.

Clearance makes the layer dependencies operational. An action requires admissible evidence, sufficient current context, valid authority and satisfaction of the execution contract at the moment of commitment. The Decision Layer combines these checks, selects among eligible alternatives and monitors the result. Section 5 formalizes the distinction between an action that passes these checks and an action that actually produces a desirable outcome.

An eligible action still requires selection on expected consequences. For a class with an agreed objective function, the system can compare candidate actions using a domain-appropriate model and incorporate risk, cost and uncertainty. Classes involving multiple values can retain several criteria or require deliberation rather than collapsing them into a scalar. The architecture separates constraints that must hold from preferences that can be traded off. It also allows abstention, verification or escalation when the evidence is insufficient to distinguish alternatives or when the decision exceeds its authorized scope.

Decision records remain open while commitments can be revised. A change in context triggers assessment of affected decisions and rechecks the clearance conditions before irreversible execution. Measurement then closes the loop. The outcome is linked to the decision and its context, including relevant external changes. Observed results support learning, but attribution requires appropriate comparative evidence; an outcome after an action does not itself establish the action\textquotesingle s causal effect. Changes to objectives, thresholds or tool policies require the authorization defined in the People Layer.

Net decision value includes task-relevant benefits, total decision and execution costs, and the consequences of delay, correction and adverse outcomes. Where material harms cannot be meaningfully monetized, they remain separate outcome constraints and measures. Tests should assess objective attainment, service and safety outcomes, decision latency, frequency and precision of stops, repeated incidents, cost per resolved decision and human workload. The proposition can fail if coordination costs outweigh the benefits, feedback is too delayed, or the objectives fail to capture affected stakeholders\textquotesingle{} interests.

\section{The architecture as an explanatory model}\label{the-architecture-as-an-explanatory-model}

\subsection{Complementarity and the delegation boundary}\label{complementarity-and-the-delegation-boundary}

The DIF proposes that governed decision capability arises from the complementarity of its layers. Output-level reliability concerns the accuracy and appropriateness of an individual AI artifact. System-level decision reliability concerns the extent to which a sequence of decisions remains consistent with authorized objectives, valid evidence and applicable constraints. Individually acceptable recommendations can generate incompatible commitments when they compete for a shared resource. The unit of control is therefore the decision instance and its dependencies, while the unit of value is the outcome trajectory.

A simple counterexample establishes the logical separation. Suppose two individually reviewed decisions each reserve six units from a shared inventory of ten. Each reservation satisfies the local quantity limit when evaluated against the same inventory snapshot. Their combined commitment is twelve units, which exceeds the shared limit by two. The example establishes that local review alone does not imply joint feasibility, even when each recommendation is locally correct. The Tooling and Decision layers therefore require a shared-state consistency mechanism at commitment. This is a constructed example of a dependency, not evidence about how frequently such failures occur.

The delegation boundary is the set of actions that an organization authorizes under a specified set of conditions. Greater model capability can expand the set of alternatives the system can generate or evaluate. Expanding authority to execute them depends on the decision infrastructure. This distinction explains why improved model performance can increase potential organizational value before it warrants a change in delegated authority.

The formal model separates three quantities: the actions eligible under recorded governance conditions, the scope of useful delegation that can be justified by evidence about actual consequences, and the value attained across a sequence of decisions. This separation prevents a policy-compliance measure from becoming a substitute for decision quality.

\subsubsection{Action eligibility and temporal validity}\label{action-eligibility-and-temporal-validity}

Let c denote a decision class, x the information available for an instance, and a a candidate action. The model and decision engines generate a set A(c,x) of candidates, including the possibility of abstention or escalation outside the set of executable business actions. At time t, define four binary predicates E, C, H and T for evidence admissibility, context sufficiency, valid authority and execution-contract compliance, respectively. Each predicate equals one only when the relevant class-specific checks have passed. An unresolved mandatory check returns zero. Approval requirements belong to H; operational preconditions, including the state of shared resources, belong to T. The Decision Layer applies the joint clearance rule:

\begin{equation}
G(a,x,t) = E(a,x,t)\, C(a,x,t)\, H(a,x,t)\, T(a,x,t).
\label{eq:1}
\end{equation}

Each predicate is evaluated against the version of its contract in force at execution. The admissible candidate set is

\begin{equation}
\mathcal{A}^{G}(c,x,t) = \{ a \in \mathcal{A}(c,x):G(a,x,t) = 1\}.
\label{eq:2}
\end{equation}

The rule makes each of the four conditions necessary for eligibility under the DIF. Together they are sufficient for policy clearance as defined here; actual execution additionally requires a selected action and an available service. A predicate can pass on incomplete or erroneous information. Neither clearance nor the proof below establishes real-world safety. Independent evidence of correctness, outcome quality and harm remains necessary.

Temporal validity makes eligibility revisable. Let R(a) be the evidence requirements of action a. For each requirement r, the system selects an admissible record with validity interval $I_{r}$ and checks that its source, lineage and contradiction status meet the class contract. When an action is to be committed at time $t_{a}$, the evidence condition requires

\begin{equation}
E\left( a,x,t_{a} \right) = 1\  \Rightarrow \ t_{a} \in \bigcap_{r \in R(a)}I_{r}.
\label{eq:3}
\end{equation}

The intersection is a necessary temporal condition for facts required at execution; forecasts, historical observations and future commitments carry their own effective periods and acceptance rules. A material update can invalidate a record before its stated expiry. Consequently the system must check current versions, revoke affected clearances and reopen the decision when required. Atomic reservation or an equivalent consistency mechanism must couple the final clearance to commitment where concurrent actions compete for resources. Otherwise an intervening state change can defeat a valid check.

\subsubsection{Architectural complementarity and eligibility}\label{architectural-complementarity-and-eligibility}

Consider a fixed candidate population \ensuremath{\Omega} of decision--action pairs at the intended commitment times, with common model, objectives, policy requirements and external states. Let \ensuremath{\mu} be a probability measure on \ensuremath{\Omega}, normalized so that \ensuremath{\mu}(\ensuremath{\Omega}) = 1. For each gate j in \{E, C, H, T\}, let $S_{j}$ be the set of pairs that satisfy it. The share of candidates eligible for execution is

\begin{equation}
q\left( S_{E},S_{C},S_{H},S_{T} \right) = \mu\left( \bigcap_{j \in \{ E,C,H,T\}}S_{j} \right).
\label{eq:4}
\end{equation}

\textbf{Result 1 (Conditional expansion).} If an improvement to gate j enables additional legitimately admissible cases to pass while retaining all previously passing cases, its pass set expands from $S_{j}$ to $S'_{j}$ with $S_{j}$ \ensuremath{\subseteq} $S'_{j}$. Holding the other gates fixed, eligibility cannot decrease. Let $D_{j}$ denote the set of newly passing cases, $S'_{j}$ excluding $S_{j}$. The gain equals the mass of newly passing cases that satisfy all other gates:

\begin{equation}
\Delta_{j}q = \mu\left( D_{j} \cap \bigcap_{k \neq j}S_{k} \right) \geq 0.
\label{eq:5}
\end{equation}

The result follows by partitioning the new intersection into previously eligible pairs and newly eligible pairs. A strictly positive gain requires at least some cases for which gate j was the binding constraint. Thus an improvement to the model or a single layer can have no effect on action eligibility when another capability still blocks those cases. The pass-set assumption is deliberately restrictive: a more accurate control may remove cases that previously passed incorrectly, and eligibility can then contract. Such contraction may improve actual governance.

Result 2 (Complementarity of clearance). For two distinct gates i and j, compare their baseline and expanded pass sets while holding the remaining gates fixed. Let $q_{00}$ denote baseline eligibility, $q_{10}$ eligibility after improving gate i, $q_{01}$ eligibility after improving gate j, and $q_{11}$ eligibility after both improvements. Let B be the intersection of the remaining gates. Under the same nested-set assumption, the interaction is

\begin{equation}
q_{11} - q_{10} - q_{01} + q_{00} = \mu\left( D_{i} \cap D_{j} \cap B \right) \geq 0.
\label{eq:6}
\end{equation}

The identity follows by expanding the two set differences and canceling the terms counted by the single improvements. The interaction is strictly positive when some candidates need both improvements and satisfy the remaining gates. It requires neither statistical independence nor an increase in model intelligence. The result is a special case of increasing differences in complementary organizational practices (Milgrom and Roberts, 1995). It applies to clearance coverage on a fixed candidate population, not to realized utility, safety or organizational performance. Changes in candidate generation, requirements or costs can alter the interaction observed in practice.

\textbf{Proposition 3 (Architectural complementarity).} Holding model capability, the candidate population and policy requirements fixed, jointly improving two capabilities will produce a greater increase in independently verified legitimate clearance than the sum of isolated improvements when both capabilities constrain the same material cases. The effect should diminish when jointly binding constraints are rare; errors, new delays and false holds may offset the gains in actual completion.

Complementarity changes the investment decision. Consider a horizon with n noncompeting opportunities and one candidate per opportunity. Assume each newly eligible candidate can be completed, has the same positive expected incremental value v before architecture costs, and meets the same harm limits. Let $C_{i}$ and $C_{j}$ be the incremental costs of improving the individual gates, and $C_{ij}$ the cost of improving both. The difference between the joint net benefit and the sum of the individual net benefits is n v times the interaction in Equation (6), less the incremental joint-cost difference ($C_{ij}$ \ensuremath{-} $C_{i}$ \ensuremath{-} $C_{j}$). Joint investment can therefore have positive net value when either isolated investment would lose value. It requires the value of jointly enabled decisions, together with any shared-cost savings, to exceed the combined shortfall of the individual investments. This conditional implication links the architecture to the economics of adoption. Unequal value, resource competition and changing risk require the policy-level evaluation below.

\subsubsection{The governed delegation frontier}\label{the-governed-delegation-frontier}

Eligibility is a condition of action; delegation is an organizational choice. Let z describe the implemented capabilities of the five layers, m the underlying model and engines, and \ensuremath{\Pi}(z,m) the set of available decision policies for a class. A policy \ensuremath{\pi} maps the observed decision history to selection, verification, escalation, abstention or execution. It must enforce clearance at commitment. The Decision Layer coordinates the policy over successive instances; the ledger retains the state on which later decisions depend.

For a fixed decision population and evaluation horizon, define D(\ensuremath{\pi}) as the expected fraction of all decision opportunities completed autonomously within their deadlines and independently assessed as justified and compliant. Human-approved actions are excluded from its numerator. Let V(\ensuremath{\pi}) be expected net organizational value relative to the best relevant non-delegated alternative, including integration, operating, review, delay and correction costs over the same horizon. Let $R_{k}$(\ensuremath{\pi}) denote expected harm or violation probability for risk dimension k, and K(\ensuremath{\pi}) a governance resource cost measured in a common unit. A class owner defines acceptable limits $r_{k}$ and budget b, subject to legal and non-delegable constraints. Define P(z,m;r,b) as the subset of \ensuremath{\Pi}(z,m) satisfying V(\ensuremath{\pi}) \ensuremath{\geq} 0, K(\ensuremath{\pi}) \ensuremath{\leq} b and $R_{k}$(\ensuremath{\pi}) \ensuremath{\leq} $r_{k}$ for every risk dimension k. We define the governed delegation frontier as

\begin{equation}
F\left( z,m;\mathbf{r},b \right) = \sup\{ D(\pi):\pi \in P\left( z,m;\mathbf{r},b \right)\}.
\label{eq:7}
\end{equation}

The policy set in Equation (7) excludes actions prohibited by binding rules. If no policy satisfies the constraints, the frontier is undefined for that configuration; the organization must revise the design or retain an independently lawful alternative. For decisions with contested objectives, separate benefit thresholds or a deliberative rule replace the scalar value condition. Harm dimensions can remain separate, and tail-risk or distributional limits can supplement expected risks. This formulation distinguishes productive autonomy from activity that merely avoids human review.

\textbf{Result 3 (Conditional frontier expansion).} With m, the decision population, evaluation horizon and limits held fixed, suppose an architecture improvement preserves every previously feasible policy with no deterioration in its evaluated coverage, risk, cost or net value. Every previously feasible policy then remains feasible in the improved architecture. The supremum of coverage cannot decrease. It strictly increases if and only if a feasible policy in the improved architecture achieves coverage above the earlier frontier. This result follows from feasible-set inclusion. It does not assume that adding controls automatically expands the frontier: new maintenance costs, delays, errors or legal restrictions may remove previously feasible policies. In that case the direction of change is empirical.

\textbf{Proposition 4 (Governed delegation frontier).} Holding model capability and decision-class conditions comparable, organizations with more effective evidence, context, authority and execution interfaces will achieve greater justified autonomous completion at common risk and cost limits when deficiencies in those interfaces constrain delegation. The effect should be smaller where model reasoning, irreversibility or non-delegable authority is the binding constraint.

\subsubsection{Outcome-directed coordination and learning}\label{outcome-directed-coordination-and-learning}

The frontier concerns the extent of justified delegation. The Decision Layer determines how that authority contributes to outcomes. Let $s_{t}$ denote the operational state at decision cycle t, $a_{t}$ the selected eligible action, and $w_{t}$ external changes. The environment evolves according to a domain-specific transition f, and the observed outcome $y_{t}$ is evaluated against the objectives and safeguards of the class. In a decision class with an agreed scalar value function, an outcome-directed policy can be represented by

\begin{equation}
s_{t + 1} = f\left( s_{t},a_{t},w_{t} \right),\quad\quad J(\pi) = \mathbb{E}_{\pi}\left( \sum_{t = 0}^{N - 1}\gamma^{t}u\left( s_{t},a_{t},s_{t + 1} \right) \right).
\label{eq:8}
\end{equation}

Here N is the evaluation horizon in decision cycles, \ensuremath{\gamma} is a discount factor between zero and one, and u records the incremental value and relevant operating costs of each transition. Hard constraints remain in force at each action; they are not exchanged for greater utility. Class-level fixed investment costs belong in V. The representation accommodates forecasting, optimization and simulation without requiring a particular learning algorithm. In multi-objective settings, the vector of effects and its decision rule replace J. An outcome loop also permits abstention or escalation when no suitable action is available.

The ledger makes evidence revisions, policy changes and outcomes attributable to decision histories. Learning occurs when the organization uses those records to revise a source contract, context package, decision rule or tool after review. A feedback loop alone does not ensure improvement. Delayed outcomes, confounding events, proxy objectives and incorrect attribution can reinforce poor rules. The People Layer therefore authorizes changes to the decision class, and Tooling verifies the revised contracts before authority expands.

\textbf{Proposition 5 (Outcome-directed learning).} For recurring decision classes with sufficiently timely and attributable outcomes, integrating the prerequisite capabilities into a governed loop that revises decision rules from persistent outcome records will increase net decision value across successive cycles relative to otherwise comparable integrated workflows with fixed rules, at common risk and authority limits. The effect should increase with recurring, correctable errors and reusable knowledge; delayed or confounded feedback and coordination costs may eliminate it.

Reuse of validated evidence and execution contracts offers a related investment implication. The marginal cost of establishing an additional decision class may fall when contracts transfer across classes at equivalent assurance. Domain differences, privacy restrictions and integration overhead can limit reuse; total cost may remain higher over short horizons. The economic benefit is an open evaluation question.

\subsection{A staged progression of decision authority}\label{a-staged-progression-of-decision-authority}

Organizations can implement the architecture for one decision class and expand it as evidence of performance accumulates. At the assistance stage, AI prepares or interprets information while a person selects and executes the action. At the recommendation stage, the system compares feasible actions using governed evidence and context. At the supervised execution stage, authorized tools carry out individually approved actions. At the bounded delegation stage, a policy authorizes a restricted set of actions without individual approval. At the outcome-directed stage, the decision system coordinates successive decisions under an approved objective and authority boundary. A class can remain at any stage appropriate to its consequences and applicable requirements.

\begin{figure}[!htbp]
\centering
\includegraphics[width=\linewidth,height=0.76\textheight,keepaspectratio]{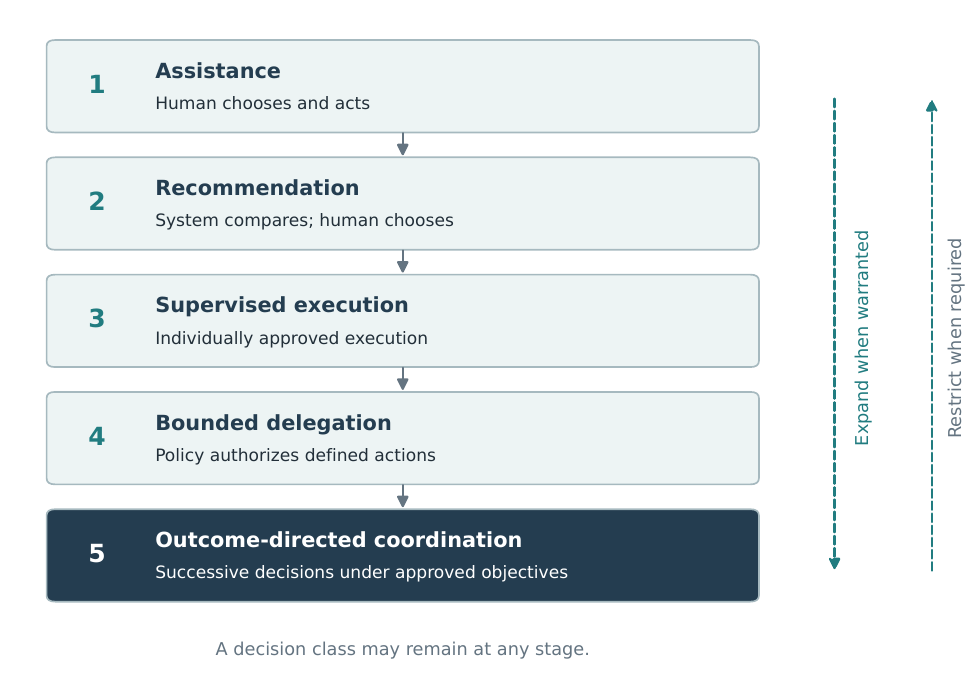}
\caption{Conditional progression of decision authority. A class can remain at, advance from or return to a stage. Conceptual diagram rendered with Matplotlib using ChatGPT (OpenAI, GPT-6.2)-assisted code; no empirical data depicted.}
\label{fig:4}
\end{figure}

Progression is conditional and reversible. Each transition requires evidence of the relevant informational capabilities, tool behavior, ownership and outcome measures. An organization may expand authority by increasing the monetary limit of an approved operation, adding an action type or reducing the frequency of individual approvals. It can narrow authority when inputs lose validity, performance deteriorates or external obligations change. Decisions with irreversible effects, weak feedback or substantial rights implications warrant more stringent independent review and intervention mechanisms.

The sequence constitutes a foresight model for the organizational consequences of agentic AI. Three trajectories are plausible. Organizations may retain assistance as their predominant mode because the costs of integration or the nature of their decisions constrain delegation. Others may develop bounded execution for well-structured decision classes and retain human discretion over complex exceptions. Organizations with mature shared evidence and decision infrastructure may coordinate several outcome-directed loops. These scenarios are conditional projections rather than predictions of adoption rates. Observable indicators include the share of decisions with evidence and authority records, the prevalence of validated execution interfaces, the allocation of intervention rights and the ability to link decisions to outcomes.

The frontier provides an explanation for divergent adoption paths even as access to capable models becomes widespread. Where repeated decisions share evidence and execution contracts, investment in governance can create reusable infrastructure and progressively lower the cost of adding decision classes. Where actions are irreversible, objectives contested or feedback weak, the frontier may remain close to supervised decision-making. A third path combines delegated routine decisions with strengthened professional authority over exceptions. These are competing organizational futures shaped by the capability and institutional constraints in Equation (7), rather than a universal maturity sequence.

The corresponding shift in management is from approving every operation to designing the conditions under which operations may proceed. This shift changes professional work: defining objectives and acceptable risk, maintaining evidence contracts, judging exceptions and evaluating outcomes become central responsibilities. Organizations may gain decision capacity while concentrating power in those who define the contracts. Effective contestation, independent assurance and the distribution of intervention rights therefore determine whether expanded delegation serves wider organizational and societal interests.

\section{Application: governed service commitments}\label{application-governed-service-commitments}

A constructed service-commitment example illustrates the complete architecture. A distributor seeks to improve the proportion of promised orders delivered on time while maintaining throughput, contractual compliance and acceptable cost. The decision class comprises delivery commitments and revisions. The decision owner authorizes the service objective and permitted alternatives, including alternative locations, delivery windows and escalation for exceptional terms.

At the Truth Layer, the system obtains versioned inventory, reservations, transport capacity, customer commitments and relevant cost facts. A discrepancy between the warehouse and planning system remains unresolved until the designated rule establishes which quantity can support a commitment. At the Context Layer, the entity profile supplies customer-specific obligations; the environment blueprint identifies fulfillment dependencies; the lens supplies priority and service constraints; World View reports disruptions; and Guardrail Memory identifies previously reviewed failure patterns.

At the People Layer, the service owner establishes acceptable commitments and the workflow owner assigns exceptions to the appropriate teams. The system owner validates the forecast and execution services. At the Tooling Layer, a forecasting engine estimates feasible delivery windows and an allocation engine compares alternatives. A reservation service checks availability and permissions before committing the selected inventory. The Console links each request and result to the decision record.

The decision system diagnoses recurring failures against the service measure, evaluates changes in allocation and delivery windows, selects eligible actions and executes within the approved authority boundary. Suppose a disruption occurs after selection and before the reservation becomes final. World View records the disruption; the ledger identifies open commitments dependent on the affected route; the loop reassesses feasibility and obtains new authorization where required. Measurement records fulfillment, throughput, cost and affected service groups. The owner reviews whether the authority boundary should expand or contract.

This example shows the distinction between improving the ability of a person to answer a customer and improving the organization\textquotesingle s ability to fulfill a commitment. The architecture connects the answer to evidence, a feasible operation, the authority to commit and the result. Its value in practice would depend on the accuracy of the services, the costs of integration and whether the new process improves outcomes relative to existing practice.

\subsection{Analytical illustration of complementary capabilities}\label{analytical-illustration-of-complementary-capabilities}

Consider 100 equally weighted candidate delivery commitments for which the authority and execution gates already pass. Assume 50 satisfy both evidence and context requirements, 20 fail only the evidence gate, 10 fail only the context gate and 20 fail both. Correcting a gate resolves its deficiencies without relaxing policy or removing previously admissible cases.

Evidence correction alone raises eligibility from 50\% to 70\%; context correction alone raises it to 60\%. Resolving both raises it to 100\% under these assumptions. The interaction in Equation (6) is 1.00 \ensuremath{-} 0.70 \ensuremath{-} 0.60 + 0.50 = 0.20, equivalent to 20 percentage points. These are the commitments that require both improvements. The example illustrates why a joint investment can enable opportunities that isolated investments cannot. Its quantities are assumed, not observed; the gain concerns clearance eligibility, not successful delivery, decision quality, net value or useful delegation. Those outcomes require independent evaluation.

Temporal validity can also change the result for one commitment. Suppose the inventory reservation is valid from 09:00 to 11:00 and transport capacity from 09:30 to 12:00. Their common validity window is 09:30 to 11:00, subject to intervening updates. A recommendation at 10:00 can pass the evidence gate, while its proposed execution at 11:15 cannot rely on the same inventory record. Renewing the reservation or escalating the decision is required before clearance. This is the mechanism in Equation (3), illustrated with assumed times.

The same logic can support a financial institution\textquotesingle s liquidity allocation, an industrial organization\textquotesingle s maintenance scheduling or a public agency\textquotesingle s service-resource allocation. Each class requires different evidence, constraints, decision engines, stakeholder protections and legal limits. The architecture transfers the relationships between capabilities while leaving domain-specific judgments to their respective institutions.

\section{Discussion}\label{discussion}

\subsection{Contributions to theory}\label{contributions-to-theory}

The DIF extends human--AI decision-making research by specifying the infrastructure through which delegation becomes a governed organizational capability. Decision-making can be allocated between humans and AI through alternative organizational structures (Shrestha et al., 2019). The DIF specifies how organizations can support such allocations with explicit evidence, context and enforceable authority. Its distinction between the decision class and instance allows delegation to vary with the situation while preserving reusable organizational rules.

The framework contributes to the automation--augmentation literature by treating the two as operating modes of a shared decision infrastructure. The same evidence and contextual capabilities can support human judgment or bounded automated action. Feedback from both modes supplies an institutional record for improving decision rules and tools. This relationship provides a mechanism through which organizations can adjust the allocation of authority as capabilities and circumstances change, rather than treating automation as a one-time replacement of human work.

The architecture connects output-level reliability to system-level decision reliability by specifying how sociotechnical control becomes operational at the point of decision. System safety locates reliability in relationships between components and their controllers (Dobbe, 2022). The DIF advances this perspective by distinguishing clearance coverage, useful delegation under risk and cost limits, and value across decision trajectories. Results 1 and 2 explain when independently improved capabilities can produce joint gains in clearance; Result 3 identifies the conditions under which such improvements can expand the governed delegation frontier. These are conditional analytical results. Propositions 3 and 4 specify their empirical implications for organizations using comparable AI models.

The DIF also advances a decision-centered view of organizational value from GenAI. Task-level productivity remains an important outcome, but the value of a decision system includes the consequences of its actions and the organizational capacity to learn from them. The persistent record connects the two time scales: individual decisions produce outcomes, and reviewed outcomes inform the contracts that govern subsequent decisions. Proposition 5 identifies conditions under which governed learning can create an organizational capability whose value accumulates beyond individual tasks. The economics of reusing validated contracts remain a separate investment question.

The model treats governance and value as distinct and related dimensions. An organization can increase clearance coverage without improving realized outcomes, improve outcomes without expanding autonomy, or reduce governance costs without changing the model. The frontier distinguishes these paths and gives theory a common basis for comparing technological and organizational interventions. It also explains why a nominal maturity score cannot establish governed decision capability: capability must be evaluated on a specified class, population, horizon and risk boundary.

\subsection{Implications for managers and technology developers}\label{implications-for-managers-and-technology-developers}

Managers can organize AI investment around decision classes with a material outcome, recurring demand and an identifiable authority boundary. The first investment decision is which class warrants an integrated capability. A class with frequent decisions, reusable evidence and measurable outcomes offers a different investment profile from one whose cases are unique and whose consequences emerge only over years.

For a selected class, managers can construct a thin slice of the five layers and establish baseline performance before expanding authority. A decision-class specification records the objective, affected stakeholders, admissible evidence, required context, owners, allowed operations, escalation rules and outcome measures. It can be reviewed jointly by business, technology, assurance and relevant professional functions. The resulting governance artifacts are reusable across models and interfaces.

Technology developers can treat these artifacts as interfaces. Evidence contracts support interoperability between data systems and models. Context packages provide explicit information requirements. Authorization policies connect identity, purpose and permission. The Console provides a logical enforcement boundary. The ledger connects events and outcomes across tools. This modularity allows an organization to replace a model or engine while retaining its decision governance, provided the replacement satisfies the relevant contracts and validation conditions.

Investment should be evaluated against the best available alternative, including a non-GenAI workflow where appropriate. The value case includes better decisions, reduced avoidable rework, faster commitments and accumulated organizational knowledge. The cost case includes verification, integration, model use, human review, maintenance and delay. Decision classes for which the incremental value remains negative should retain a simpler operating mode. This principle keeps governance proportional to the benefits and consequences of delegation.

\subsection{Implications for regulators and society}\label{implications-for-regulators-and-society}

The shift toward systems that can commit resources or affect people increases the importance of governance over the decision trajectory. Regulators can examine whether an organization can reconstruct the evidence and authority underlying a consequential action, demonstrate that limits were enforced and establish who could intervene. These artifacts complement existing model-level assessments by connecting technical behavior to organizational responsibility.

The DIF does not replace statutory or sector-specific obligations. The EU AI Act, for example, establishes requirements that depend on the classification and role of the regulated actor, including human oversight provisions for applicable high-risk systems. The framework can help organizations translate applicable obligations into operational controls, but compliance requires separate legal assessment. In contexts involving fundamental rights, affected persons may require information, access to remedies and independent review beyond internal ownership arrangements.

The distribution of decision authority also has consequences for work. Employees may gain access to knowledge and analytical services previously concentrated in specialist roles. They may also lose opportunities to exercise judgment when routine decisions move into automated workflows. The People Layer makes the maintenance of competence, appropriate discretion and channels for contestation part of implementation. Organizational adoption should therefore be evaluated through workforce and stakeholder outcomes alongside productivity.

Policy development can use the distinction between an assistance interface and a decision system to make oversight proportionate to action authority. Systems authorized to execute a consequential change merit scrutiny of evidence validity, permissions, intervention and aggregate effects, regardless of whether their interface is conversational. The architecture provides a shared vocabulary for examining these properties without assuming that one organizational configuration suits every institution.

\subsection{Research agenda and empirical evaluation}\label{research-agenda-and-empirical-evaluation}

Five propositions organize the empirical agenda around decision-grade knowledge (P1), enforceable authority (P2), architectural complementarity (P3), the governed delegation frontier (P4) and outcome-directed learning (P5). Table 5 specifies comparative measures and observations that would challenge each claim. The analytical results in Section 5 establish consequences of explicit assumptions; they do not establish the frequency of jointly binding constraints, the accuracy of checks or the performance of implemented decision systems.

\textbf{Table 5.} Propositions, evaluation measures and comparative designs.

\begingroup\small
\begin{longtable}[]{@{}
  >{\raggedright\arraybackslash}p{(\columnwidth - 4\tabcolsep) * \real{0.2550}}
  >{\raggedright\arraybackslash}p{(\columnwidth - 4\tabcolsep) * \real{0.3246}}
  >{\raggedright\arraybackslash}p{(\columnwidth - 4\tabcolsep) * \real{0.4204}}@{}}
\toprule\noalign{}
\begin{minipage}[b]{\linewidth}\raggedright
\textbf{Proposition}
\end{minipage} & \begin{minipage}[b]{\linewidth}\raggedright
\textbf{Observable measures}
\end{minipage} & \begin{minipage}[b]{\linewidth}\raggedright
\textbf{Comparative test / counterevidence}
\end{minipage} \\
\midrule\noalign{}
\endhead
\bottomrule\noalign{}
\endlastfoot
\textbf{P1 Decision-grade knowledge} & Grounded feasible completion; evidence reversals; omitted constraints; verification cost & Generic retrieval and context. No gain in independently assessed completion despite improved evidence and context challenges the claim. \\
\textbf{P2 Enforceable decision authority} & Joint attribution and authorized execution; exception time; false holds; intervention cost & Informal ownership or model-mediated enforcement. No improvement in joint integrity, or inability to intervene, challenges the mechanism. \\
\textbf{P3 Architectural complementarity} & Interaction in independently verified legitimate clearance; false clearance and holds & Paired factorial gate improvements on common candidates. Nonpositive interaction despite jointly binding legitimate constraints challenges implementation or assumptions. \\
\textbf{P4 Governed delegation frontier} & Justified autonomous completion at common risk and budget; net value & Same model and comparable control functions. Equal or lower coverage when interfaces bind challenges the architectural advantage. \\
\textbf{P5 Outcome-directed learning} & Net value over cycles; repeated avoidable errors; competence and harm measures & Governed feedback versus frozen rules at common risk and authority. No improvement despite attributable, timely feedback challenges the claim. \\
\end{longtable}
\endgroup

Governed decision capability requires a profile rather than an unvalidated composite score. For each class and horizon, the organization records evidence validity and contradiction handling, contextual constraint coverage, answerability and effective intervention, execution integrity, and value across the outcome trajectory. Indicators are evaluated against independently specified reference judgments or observed outcomes, not solely the system\textquotesingle s own clearance records. Each dimension retains its denominator and units. A high outcome score cannot compensate for a prohibited action or an unacceptably high risk of harm. Comparison across classes requires either common evaluation conditions or explicit adjustment for their different stakes and opportunity populations.

The central measures distinguish clearance from actual justification. Let N be the number of decision opportunities in a fixed evaluation set, including blocked or escalated cases. For each opportunity i, let $J_{i}$ equal one if an independently assessed instance is completed autonomously, within its deadline, with justified and compliant action, and zero otherwise. For a specified incident category, let $L_{i}$ equal one if a harmful or impermissible outcome occurs, and zero otherwise. Equation (9) gives the sample estimates of useful delegation and incident risk:

\begin{equation}
\widehat{D} = \frac{1}{N}\sum_{i = 1}^{N}J_{i},\quad\quad\widehat{R} = \frac{1}{N}\sum_{i = 1}^{N}L_{i}.
\label{eq:9}
\end{equation}

Independent assessment should also record cases where no action is appropriate. Inappropriate holds, justified abstentions, unresolved cases and false clearances require separate rates; a policy that stops everything may exhibit low incident risk while attaining no useful delegation. When rare severe events determine deployment eligibility, an observed zero incident count is insufficient to establish an acceptable risk bound. Report uncertainty and cluster dependence across shared resources and time periods; compare risk dimensions separately.

A controlled prototype is the most direct test of the mechanism in Section 5. A repeated allocation or service-commitment environment can provide known constraints, changes between selection and execution, and independently evaluated feasible alternatives. Hold the underlying model, data access, computational budget and decision requirements comparable. Compare a conventional copilot, a retrieval-and-tool workflow, a governed agent with equivalent individual safeguards, and a DIF implementation with explicit class-level dependencies and feedback. The comparison with the governed agent isolates the value of the architecture\textquotesingle s interfaces rather than the mere presence of controls. Include a non-GenAI decision engine where it offers a meaningful benchmark.

Within that experiment, a paired factorial comparison of evidence and context improvements can estimate the interaction in Equation (6). A second comparison can vary the authorization threshold across a prespecified risk and cost range to estimate the frontier in Equation (7). Use common candidate instances for the first analysis; for the second, allow policies to generate and select different candidates but keep the opportunity population fixed. Report effect estimates and uncertainty for decision regret or objective attainment, justified completion, false holds, unauthorized state changes, latency and total costs. Stress cases should include valid opportunities, conflicting or stale evidence, shared-resource commitments, legitimate exceptions and changes in authority. The prototype can test formal enforcement and simulated outcome effects; it cannot establish human competence, actual accountability relationships or organization-wide adoption. To isolate learning in P5, compare the full DIF with an otherwise identical DIF whose decision-class contracts remain fixed across cycles. A separate comparison with isolated workflows addresses the value of outcome-directed coordination.

Field studies can examine how the architecture performs when embedded in an organization. A phased rollout across comparable decision classes or units can provide evidence on throughput, service outcomes, costs and exception handling. Where feasible, randomized or staggered assignment and prespecified outcome measures should separate the effect of the architecture from changes in model capability, workload and organizational readiness. Researchers should record implementation fidelity, because a nominally present control may have limited operational coverage.

Structured expert assessment can complement the prototype by testing whether practitioners and domain researchers can identify the required functions, distinguish their interfaces and apply the decision-class specification consistently. Such evidence can refine content validity and feasibility. Actual organizational learning, human control and governance efficiency require field or longitudinal evidence because these mechanisms depend on behavior, institutional context and the cost of implementation.

Longitudinal analysis can test whether the system improves through experience. Researchers can track changes in the frequency of repeated incidents, correction latency, decision coverage and independent human competence. They can examine whether expanding authority changes the distribution of outcomes across groups, and whether changes in model or policy alter the conclusions. These studies should also evaluate the countervailing costs of controls and the effects of unjustified stops.

The ordering claim is independently testable. Comparisons should distinguish the order of building capabilities from the presence of those capabilities at authorization. An organization can develop the Console before its evidence contracts mature; the model predicts that the Console\textquotesingle s execution authority should remain limited until the required evidence conditions hold. A test can vary which conditions are available and enforced at the point of action, then examine the consequences for decision quality and authority integrity. If the proposed dependencies add no explanatory value after controlling for the presence of individual safeguards, the layered account requires revision.

A research program should report both unconditional outcomes and outcomes conditional on execution. A system can improve the apparent accuracy of executed actions by rejecting most cases. Researchers should report coverage, appropriate abstention, false holds, cost and delay alongside accuracy or objective attainment. This evaluation prevents a decision system from appearing effective merely because it exercises little authority.

\subsection{Boundary conditions and limitations}\label{boundary-conditions-and-limitations}

The DIF is a theoretical specification with conditional analytical results and testable propositions. The analytical derivations establish properties of the stated model, not the performance of an implemented architecture. The evidence synthesized from prior research concerns related mechanisms; it does not establish integrated DIF performance. The three preprints cited for persistent state, context sufficiency and temporal decision validity provide preliminary technical support in their respective settings and require independent replication before generalization.

The framework applies most directly to recurring, data-dependent decisions with identifiable decision rights and observable outcomes. Its use in novel strategic decisions, professional judgments and contexts with contested objectives requires adaptation. In such settings, the architecture can organize evidence and authority while retaining deliberation and human decision-making. A scalar objective or automated outcome loop may be inappropriate.

The proposed five layers are analytically distinct but need not correspond to departments, technologies or implementation projects. Alternative decompositions may achieve equivalent control. The architecture\textquotesingle s contribution depends on whether its interfaces explain differences in organizational capability beyond individual controls and alternative architectures. The nested-pass-set and policy-preservation assumptions in Section 5 define conditions for the analytical results; actual interventions can violate them. In particular, a stricter control may correctly narrow eligibility and an improvement may increase cost. Neither an expanded candidate set nor a larger clearance rate proves increased useful delegation.

Several trade-offs remain open. Shared decision infrastructure can reduce duplication while concentrating operational and governance power. Persistent records can improve accountability while creating privacy and security obligations. Formal context and guardrails can improve consistency while limiting discretion. Outcome optimization can distort behavior when the objective omits relevant interests. The model treats these trade-offs as conditions of governance and proposes evaluation across benefits, costs, rights and adverse effects.

The literature synthesis is purposive. GCEA and earlier decision intelligence frameworks establish substantial overlap with the DIF. Table 2 locates the proposed contribution in class-level dependencies and conditional delegation; it does not establish that competing systems lack equivalent functions. Comparative implementation and evaluation remain necessary to determine incremental explanatory and practical value. The measurement profile is a specification for evaluation, not a validated psychometric instrument.

\section{Conclusion}\label{conclusion}

Generative AI expands the organizational reach of intelligence by making knowledge available within decisions and by connecting that knowledge to computational tools. The next step is to organize those capabilities around outcomes and the authority to pursue them. The Decision Intelligence Framework specifies how an organization can undertake that step through five complementary layers.

The architecture separates evidence, situation, authority and execution while coordinating their use across decision cycles. Their interfaces define when delegation can expand, when it must contract and how outcome evidence can inform authorized changes to the system.

The framework proposes governed decision capability as the basis for progressing from individual assistance to coordinated organizational action. Its analytical results establish when complementary improvements expand eligibility and when an expanded policy set can increase useful delegation at common risk and cost limits. Its propositions extend those relationships to organizational performance and learning. These claims identify a route through which organizations can expand decision authority while retaining responsibility for the consequences. Organizational outcomes thus become the organizing principle of AI deployment.

\section*{References}\label{references}
\begingroup\small\setlength{\parindent}{0pt}\setlength{\parskip}{5pt}

Agrawal, R.K., Tambe, W.M.A., 2026. A reference architecture for governed cognitive enterprises combining knowledge memory and decision intelligence with agentic AI under continuous assurance. Discover Artificial Intelligence 6, 1907. \url{https://doi.org/10.1007/s44163-026-02719-6}.

Askour, M., Merimi, A., 2026. When more data is not enough: the context-sufficiency frontier in generative AI personalization. arXiv preprint 2610.00654. \url{https://doi.org/10.48550/arXiv.2610.00654}.

Autio, C., Schwartz, R., Dunietz, J., Jain, S., Stanley, M., Tabassi, E., Hall, P., Roberts, K., 2024. Artificial Intelligence Risk Management Framework: Generative Artificial Intelligence Profile. NIST AI 600-1. \url{https://doi.org/10.6028/NIST.AI.600-1}.

Bakkali, S., Merimi, A., 2026. Amnesia by design, memory by necessity: persistent state for document intelligence. arXiv preprint 2609.32041. \url{https://doi.org/10.48550/arXiv.2609.32041}.

Balasubramanian, N., Ye, Y., Xu, M., 2022. Substituting human decision-making with machine learning: implications for organizational learning. Academy of Management Review 47, 448--465. \url{https://doi.org/10.5465/amr.2019.0470}.

Brynjolfsson, E., Li, D., Raymond, L., 2025. Generative AI at work. Quarterly Journal of Economics 140, 889--942. \url{https://doi.org/10.1093/qje/qjae044}.

Debenedetti, E., Zhang, J., Balunović, M., Beurer-Kellner, L., Fischer, M., Tramèr, F., 2024. AgentDojo: A dynamic environment to evaluate prompt injection attacks and defenses for LLM agents. Advances in Neural Information Processing Systems 37. \url{https://doi.org/10.52202/079017-2636}.

Dell\textquotesingle Acqua, F., McFowland III, E., Mollick, E., Lifshitz, H., Kellogg, K.C., Rajendran, S., Krayer, L., Candelon, F., Lakhani, K.R., 2026. Navigating the jagged technological frontier: field experimental evidence of the effects of artificial intelligence on knowledge worker productivity and quality. Organization Science 37, 403--423. \url{https://doi.org/10.1287/orsc.2025.21838}.

di Prisco, D., Dello Russo, S., 2026. Sensemaking and AI: unraveling individuals' reactions to the black box in a three-study investigation. Technological Forecasting and Social Change 226, 124491. \url{https://doi.org/10.1016/j.techfore.2025.124491}.

Dobbe, R.I.J., 2022. System safety and artificial intelligence. In: Bullock, J.B., et al. (Eds.), The Oxford Handbook of AI Governance. Oxford University Press. \url{https://doi.org/10.1093/oxfordhb/9780197579329.013.67}.

Doshi, A.R., Hauser, O.P., 2024. Generative AI enhances individual creativity but reduces the collective diversity of novel content. Science Advances 10, eadn5290. \url{https://doi.org/10.1126/sciadv.adn5290}.

Elish, M.C., 2019. Moral crumple zones: cautionary tales in human-robot interaction. Engaging Science, Technology, and Society 5, 40--60. \url{https://doi.org/10.17351/ests2019.260}.

European Union, 2024. Regulation (EU) 2024/1689 laying down harmonised rules on artificial intelligence (Artificial Intelligence Act). Official Journal of the European Union. \url{https://eur-lex.europa.eu/eli/reg/2024/1689/oj}.

Green, B., 2022. The flaws of policies requiring human oversight of government algorithms. Computer Law \& Security Review 45, 105681. \url{https://doi.org/10.1016/j.clsr.2022.105681}.

Greshake, K., Abdelnabi, S., Mishra, S., Endres, C., Holz, T., Fritz, M., 2023. Not what you\textquotesingle ve signed up for: compromising real-world LLM-integrated applications with indirect prompt injection. Proceedings of the 16th ACM Workshop on Artificial Intelligence and Security, 79--90. \url{https://doi.org/10.1145/3605764.3623985}.

Haefner, N., Parida, V., Gassmann, O., Wincent, J., 2023. Implementing and scaling artificial intelligence: a review, framework, and research agenda. Technological Forecasting and Social Change 197, 122878. \url{https://doi.org/10.1016/j.techfore.2023.122878}.

Hannigan, T.R., McCarthy, I.P., Spicer, A., 2024. Beware of botshit: how to manage the epistemic risks of generative chatbots. Business Horizons 67, 471--486. \url{https://doi.org/10.1016/j.bushor.2024.03.001}.

Hou, Y., Pascale, A., Carnerero-Cano, J., Tchrakian, T., Marinescu, R., Daly, E., Padhi, I., Sattigeri, P., 2024. WikiContradict: A benchmark for evaluating LLMs on real-world knowledge conflicts from Wikipedia. Advances in Neural Information Processing Systems 37. \url{https://doi.org/10.52202/079017-3481}.

Huang, K.G., Su, Y.-S., Chen, J., Kajikawa, Y., 2025. Shaping the future through developing and managing breakthrough innovations: a new conceptual framework. Technological Forecasting and Social Change 214, 124039. \url{https://doi.org/10.1016/j.techfore.2025.124039}.

IMDA, 2026. Singapore launches new Model AI Governance Framework for Agentic AI. Infocomm Media Development Authority, Singapore. \url{https://www.mddi.gov.sg/newsroom/singapore-launches-new-model-ai-governance-framework-for-agentic-ai--/}.

ISO/IEC, 2023. ISO/IEC 42001:2023. Information technology -- Artificial intelligence -- Management system. International Organization for Standardization. \url{https://webstore.iec.ch/en/publication/90574}.

Jaakkola, E., 2020. Designing conceptual articles: four approaches. AMS Review 10, 18--26. \url{https://doi.org/10.1007/s13162-020-00161-0}.

Janssen, M., 2025. Responsible governance of generative AI: conceptualizing GenAI as complex adaptive systems. Policy and Society 44, 38--51. \url{https://doi.org/10.1093/polsoc/puae040}.

Janssen, M., Brous, P., Estevez, E., Barbosa, L.S., Janowski, T., 2020. Data governance: organizing data for trustworthy artificial intelligence. Government Information Quarterly 37, 101493. \url{https://doi.org/10.1016/j.giq.2020.101493}.

Keding, C., Meissner, P., 2021. Managerial overreliance on AI-augmented decision-making processes: how the use of AI-based advisory systems shapes choice behavior in R\&D investment decisions. Technological Forecasting and Social Change 171, 120970. \url{https://doi.org/10.1016/j.techfore.2021.120970}.

Klingbeil, A., Grützner, C., Schreck, P., 2024. Trust and reliance on AI: an experimental study on the extent and costs of overreliance on AI. Computers in Human Behavior 160, 108352. \url{https://doi.org/10.1016/j.chb.2024.108352}.

Kolt, N., Shur-Ofry, M., Cohen, R., 2025. Lessons from complex systems science for AI governance. Patterns 6, 101341. \url{https://doi.org/10.1016/j.patter.2025.101341}.

Liu, N.F., Lin, K., Hewitt, J., Paranjape, A., Bevilacqua, M., Petroni, F., Liang, P., 2024. Lost in the middle: how language models use long contexts. Transactions of the Association for Computational Linguistics 12, 157--173. \url{https://doi.org/10.1162/tacl_a_00638}.

Madanaguli, A., Sjödin, D., Parida, V., Mikalef, P., 2024. Artificial intelligence capabilities for circular business models: research synthesis and future agenda. Technological Forecasting and Social Change 200, 123189. \url{https://doi.org/10.1016/j.techfore.2023.123189}.

Merimi, A., Bakkali, S., Sakat, A., 2026. Fresh at decision, stale at action: routing new information to LLM decisions already made. arXiv preprint 2610.18126. \url{https://doi.org/10.48550/arXiv.2610.18126}.

Milgrom, P., Roberts, J., 1995. Complementarities and fit: strategy, structure, and organizational change in manufacturing. Journal of Accounting and Economics 19, 179--208. \url{https://doi.org/10.1016/0165-4101(94)00382-F}.

Moser, R., Rengarajan, S., Narayanamurthy, G., 2021. Decision intelligence: creating a fit between intelligence requirements and intelligence processing capacities. IIM Kozhikode Society \& Management Review 10, 160--177. \url{https://doi.org/10.1177/22779752211017386}.

NIST, 2023. Artificial Intelligence Risk Management Framework (AI RMF 1.0). NIST AI 100-1. \url{https://doi.org/10.6028/NIST.AI.100-1}.

Novelli, C., Taddeo, M., Floridi, L., 2024. Accountability in artificial intelligence: what it is and how it works. AI \& Society 39, 1871--1882. \url{https://doi.org/10.1007/s00146-023-01635-y}.

OMG, 2014. Business Process Model and Notation (BPMN), version 2.0.2. Object Management Group. \url{https://www.omg.org/spec/BPMN/2.0.2}.

OMG, 2024. Decision Model and Notation (DMN), version 1.5. Object Management Group. \url{https://www.omg.org/spec/DMN/1.5}.

Pi, S., Ma, X., Wang, J., 2026. ``Learning by changing'': a dual-case study on the knowledge orchestration in developing enterprise situated-AI capabilities. Technological Forecasting and Social Change 228, 124667. \url{https://doi.org/10.1016/j.techfore.2026.124667}.

Pizzichini, L., Caboni, F., Palladino, R., Vrontis, D., 2026. Regulatory orchestration in immersive retail innovation systems: a capability-based framework for AI and XR governance. Technological Forecasting and Social Change 232, 124844. \url{https://doi.org/10.1016/j.techfore.2026.124844}.

Pratt, L., Bisson, C., Warin, T., 2023. Bringing advanced technology to strategic decision-making: the Decision Intelligence/Data Science (DI/DS) Integration framework. Futures 152, 103217. \url{https://doi.org/10.1016/j.futures.2023.103217}.

Raisch, S., Krakowski, S., 2021. Artificial intelligence and management: the automation--augmentation paradox. Academy of Management Review 46, 192--210. \url{https://doi.org/10.5465/amr.2018.0072}.

Santoni de Sio, F., van den Hoven, J., 2018. Meaningful human control over autonomous systems: a philosophical account. Frontiers in Robotics and AI 5, 15. \url{https://doi.org/10.3389/frobt.2018.00015}.

Shrestha, Y.R., Ben-Menahem, S.M., von Krogh, G., 2019. Organizational decision-making structures in the age of artificial intelligence. California Management Review 61(4), 66--83. \url{https://doi.org/10.1177/0008125619862257}.

Siaw, C.A., Amankwah-Amoah, J., 2026. Sustainable technology evolution in innovation ecosystems: a regulatory framework for (non)-convergent technologies. Technological Forecasting and Social Change 226, 124593. \url{https://doi.org/10.1016/j.techfore.2026.124593}.

Strauch, B., 2018. Ironies of automation: still unresolved after all these years. IEEE Transactions on Human-Machine Systems 48, 419--433. \url{https://doi.org/10.1109/THMS.2017.2732506}.

Taeihagh, A., 2025. Governance of generative AI. Policy and Society 44, 1--22. \url{https://doi.org/10.1093/polsoc/puaf001}.

Trunk, A., Birkel, H., Hartmann, E., 2020. On the current state of combining human and artificial intelligence for strategic organizational decision making. Business Research 13, 875--919. \url{https://doi.org/10.1007/s40685-020-00133-x}.

Vaccaro, M., Almaatouq, A., Malone, T., 2024. When combinations of humans and AI are useful: a systematic review and meta-analysis. Nature Human Behaviour 8, 2293--2303. \url{https://doi.org/10.1038/s41562-024-02024-1}.

\endgroup

\end{document}